\documentclass[11pt]{article}

\usepackage[preprint]{acl}

\usepackage{times}
\usepackage{latexsym}
\usepackage[T1]{fontenc}
\usepackage{iftex}
\ifPDFTeX
\usepackage[utf8]{inputenc}
\fi
\usepackage{microtype}

\usepackage{inconsolata}

\usepackage{booktabs}
\usepackage{array}
\usepackage{float}
\usepackage{adjustbox}   % shrink a table only when it would overflow; never enlarge it
\usepackage[all]{nowidow}
\usepackage{graphicx}
\graphicspath{{./}{figures/}}
\usepackage{amsmath,amssymb}
\usepackage{algorithm}
\usepackage{algpseudocode}
\usepackage{longtable}
\usepackage{xcolor}
\hypersetup{
  pdftitle={SeaMem: Structured Evidence Access for Long-Term Agent Memory},
  pdfauthor={Zian Zhao, Mingxing Mu, Lu Mi},
  pdfsubject={Structured evidence access for long-term agent memory; preprint},
  pdfkeywords={long-term agent memory; structured evidence access},
}

\title{SeaMem: Structured Evidence Access for Long-Term Agent Memory}

\author{
  Zian Zhao$^{1}$\thanks{Equal contribution.}\quad
  Mingxing Mu$^{2*}$\quad
  Lu Mi$^{1}$\thanks{Corresponding author.} \\
  \textnormal{$^{1}$College of AI, Tsinghua University} \\
  \textnormal{$^{2}$School of Aerospace Engineering, Tsinghua University} \\
  \textnormal{\small\texttt{zhaoza22@mails.tsinghua.edu.cn}\quad\texttt{mmx25@mails.tsinghua.edu.cn}} \\
  \textnormal{\small\texttt{milu@mail.tsinghua.edu.cn}}
}

\begin{document}

\maketitle

\begin{abstract}
Memory systems for long-horizon agents expose more of the history to the model through richer stores or longer contexts. Yet every memory system we reproduce scores below long-context reading, the backbone LLM reading the raw history in its native context window with no memory system. Long-context reading errs on a quarter of single-hop fact consolidation questions whose answer is in context. What determines the answer is which original records reach the model. We therefore define memory's task as \emph{evidence access}: delivering the few original records a question requires. Reading by cue leaves two gaps: a \emph{visible gap}, where a record already read points to missing evidence, and an \emph{invisible gap}, where no cue exists and evidence is silently missed. We present \textbf{SeaMem}, which organizes an intact history into scopes, \textbf{Owners}: reads inside an Owner deliver few, precise original records; a \textbf{Planner} follows cues across Owners; and a \emph{structured read} gives every Owner a share of the reading budget. On MemoryAgentBench, SeaMem scores 63.3 \ensuremath{\pm} 0.6 against 59.2 for long-context reading at about half its tokens, leading where a cue exists and within two points where none does. On BEAM it attains the highest average from 100K to 1M tokens.

\end{abstract}

\section{Introduction}\label{sec:1}

Large language model agents plan, call tools and act over many steps \citep{yao2023react,shinn2023reflexion,park2023generative,wu2023autogenwu_autogen_2023}, and their histories now span hundreds of thousands to millions of tokens \citep{zhanggmemoryzhang_g-memory_nodate-1,hu2026evaluatinghu_evaluating_2026-1}. Long-term memory, which determines what part of the history the model reads for a given question, has become a central component of agent design \citep{packer2024memgptpacker_memgpt_2024-1,sumers2024coala,zhang2024memorysurvey,zeng2024structuralzeng_structural_2024}.

\begin{figure*}[t]
\centering
\includegraphics[width=0.94\linewidth]{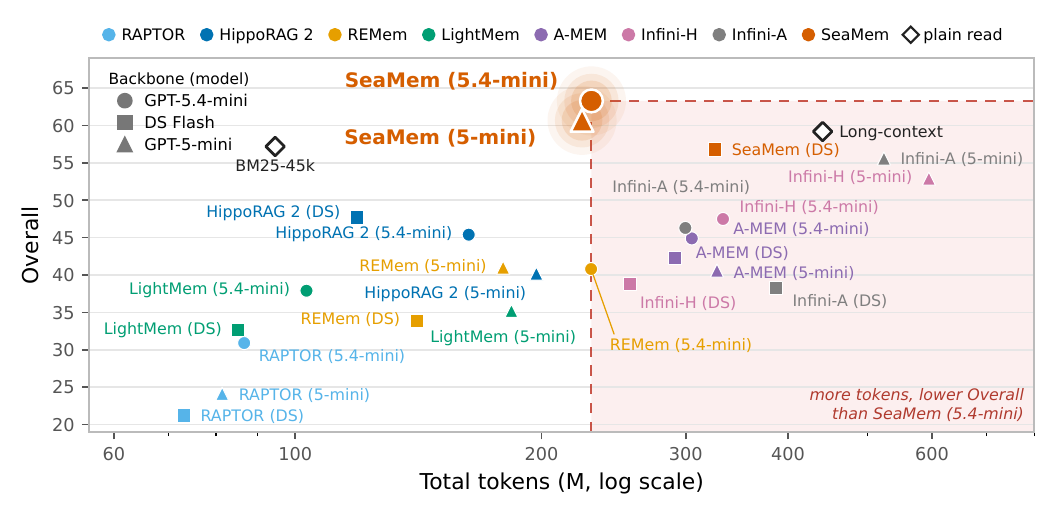}
\caption{\textbf{Overall score against total tokens (log scale) on three backbones (Table~\ref{tab:arxiv-2} for gpt-5.4-mini, Table~\ref{tab:arxiv-d-3} for gpt-5-mini, Table~\ref{tab:arxiv-d-4} for deepseek-flash).} SeaMem has the highest Overall on each backbone. On gpt-5.4-mini every system that uses fewer tokens than SeaMem scores at least 6.1 points lower, and every system that uses more scores at least 4.1 points lower (shaded region: more tokens and a lower Overall).}\label{fig:arxiv-1}
\end{figure*}

Research on agent memory has largely sought to expose more of the history to the model. One line, following retrieval-augmented generation \citep{lewis2020rag}, builds richer stores by extracting facts, notes or graphs, or by rewriting the history into summaries \citep{zhong2024memorybank,chhikara2025mem0chhikara_mem0_2025,xuamemxu_-mem_nodate,rasmussen2025zep,gutierrezraggutierrez_rag_nodate,sarthi2024raptorsarthi_raptor_2024,fang2026lightmemfang_lightmem_2026-1,ji2026infiniji_infini_2026}; another relies on longer contexts \citep{zhangbenchzhang_bench_nodate}, which now reach a million tokens \citep{hsieh2024rulerhsieh_ruler_2024}. Both assume that what is stored or placed in context will be used. Evidence against this assumption has accumulated: models use a long context unevenly \citep{liu2024lost,hsieh2024rulerhsieh_ruler_2024}, noisy or conflicting retrieved text lowers answer accuracy \citep{yu2024chainofnote,xu2024knowledgeconflicts,wang2025astuterag}, and assistants lose accuracy over sustained interactions \citep{wu2025longmemevalwu_longmemeval_2025-1}. Stronger backbones have also improved long-context reading, in which the backbone LLM reads the raw history in its native context window with no memory system. It scores 42.2 on MemoryAgentBench with GPT-4o-mini \citep{hu2026evaluatinghu_evaluating_2026-1} and 59.2 with gpt-5.4-mini in our runs, where each of six reproduced memory systems scores below BM25 retrieval over the raw history (Figure~\ref{fig:arxiv-1}, Table~\ref{tab:arxiv-2}). Yet long-context reading, with the answer in context on every single-hop fact consolidation question, answers a quarter of them incorrectly. What determines the answer is which original records reach the answering model.

\begin{figure*}[t]
\centering
\includegraphics[width=\linewidth]{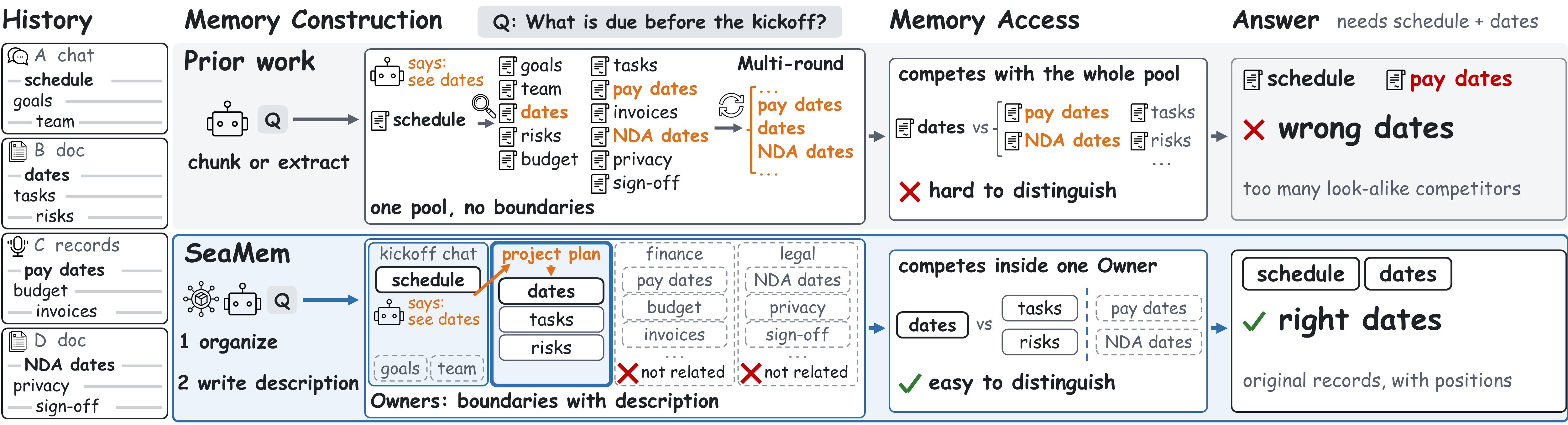}
\caption{\textbf{Structure as the entry point of a read.} The question needs a schedule and the dates it refers to; the record holding the schedule points to them. Prior work (top) searches one unbounded pool, where the required record competes with similar records from other sources in every round. SeaMem (bottom) follows the cue to one Owner, where the required record competes only with records of its own scope, and the model reads the original record. In a summary hierarchy the structure is where a read ends; in SeaMem it is where a read begins. With Owners removed and the Planner still searching in rounds, chained tasks fall from 55.0 to 43.0 (Table~\ref{tab:arxiv-4}) and multi-hop fact consolidation from 32.0 to 11.0 (Table~\ref{tab:arxiv-d-5}). The example is schematic.}\label{fig:arxiv-2}
\label{fig:cue}
\end{figure*}

We therefore define the task of memory as \emph{evidence access}: delivering to the model the original records a question requires. Since the model cannot read every record, it locates records by cues, and we distinguish two cases by whether a cue exists. When a cue exists, it identifies what to deliver. The cue may lie in the question (\emph{lookup}); the read should then return a few small records, since a larger chunk places superseded records beside the current one. It may instead lie in a record already read that points to what is missing, a \emph{visible gap} (\emph{chained}); a search over the whole history then ranks the required record among many similar ones, whereas the scope the cue points to contains far fewer (Figure~\ref{fig:arxiv-2}). When no cue exists, as when a summary draws on a whole document, the evidence is silently missed because what is in hand appears complete. This is an \emph{invisible gap} (\emph{coverage}).

We present \textbf{SeaMem}, a framework for structured evidence access. SeaMem keeps the history intact and organizes it into \textbf{Owners}, scopes with descriptions presented to the model as a directory. This single structure supports three reads: precise retrieval inside an Owner, a \textbf{Planner} that follows cues from one Owner to the next, and a \emph{structured read} that gives every Owner a share of the reading budget, so that evidence no cue points to is still represented.

Our contributions are as follows:

\begin{itemize}
\item \textbf{Finding.} Having the answer in context is not delivering it: on single-hop fact consolidation, long-context reading holds every answer and answers 76\%, while SeaMem answers 95\% from 58 tokens of original records (Table~\ref{tab:arxiv-6}). Small delivered units explain the lead where the question names its evidence; structure is needed where one record points to the next or nothing points to the evidence.
\item \textbf{Method.} SeaMem organizes an intact history into Owners, one structure that serves all three reads.
\item \textbf{Results.} SeaMem attains the highest Overall on MemoryAgentBench, 63.3 against 59.2 for long-context reading at about half its tokens, and the highest average on BEAM from 100K to 1M tokens.
\end{itemize}

\section{Related Work}\label{sec:2}

\textbf{Memory construction.} Existing systems store the history in one of three forms. \emph{Extraction} turns it into structured entries such as facts, linked notes or graphs \citep{chhikara2025mem0chhikara_mem0_2025,xuamemxu_-mem_nodate,rasmussen2025zep,gutierrezhipporaggutierrez_hipporag_nodate,gutierrezraggutierrez_rag_nodate,zhanggmemoryzhang_g-memory_nodate-1}. \emph{Rewriting} derives shorter text from it, such as summary trees, community summaries or consolidated memories \citep{sarthi2024raptorsarthi_raptor_2024,rezazadeh2025isolatedrezazadeh_isolated_2025-1,edge2025localedge_local_2025,fang2026lightmemfang_lightmem_2026-1,ji2026infiniji_infini_2026}. \emph{Source-preserving} systems keep the original records and build an index over them \citep{cui2026edgememcui_edgemem_2026-1,zhu2026lossyzhu_lossy_2026-1,qian2026echoqian_echo_2026}. SeaMem belongs to this last group: it answers from original records, and a short model-written description per scope serves as a directory.

\textbf{Memory access.} A stored history is read in one of two ways. In \emph{fixed pipelines} a procedure selects what is read, by a lexical ranking, the traversal of a summary tree or a walk over an entity graph \citep{robertson2009probabilisticrobertson_probabilistic_2009,sarthi2024raptorsarthi_raptor_2024,gutierrezraggutierrez_rag_nodate}; the question is their only cue. In \emph{model-driven access} the model chooses what to read \citep{packer2024memgptpacker_memgpt_2024-1,shu2026rememshu_remem_2026-1,ji2026infiniji_infini_2026}, by iterative retrieval \citep{trivedi2023ircot} or by navigating derived gists of a long text \citep{chen2023memwalker,lee2024readagent,li2024graphreader}; it follows cues that appear in what it reads, but only as far as it knows what it is missing. Derived summaries give a global view \citep{edge2025localedge_local_2025} and diversity reranking spreads a budget within what the question resembles \citep{carbonell1998mmr}. The structured read differs from all of these: its scopes are fixed before any question, every selected scope receives a share of the budget without a model call, and what is read is the original record.

\section{SeaMem}\label{sec:3}

\begin{figure*}[t]
\centering
\includegraphics[width=\linewidth]{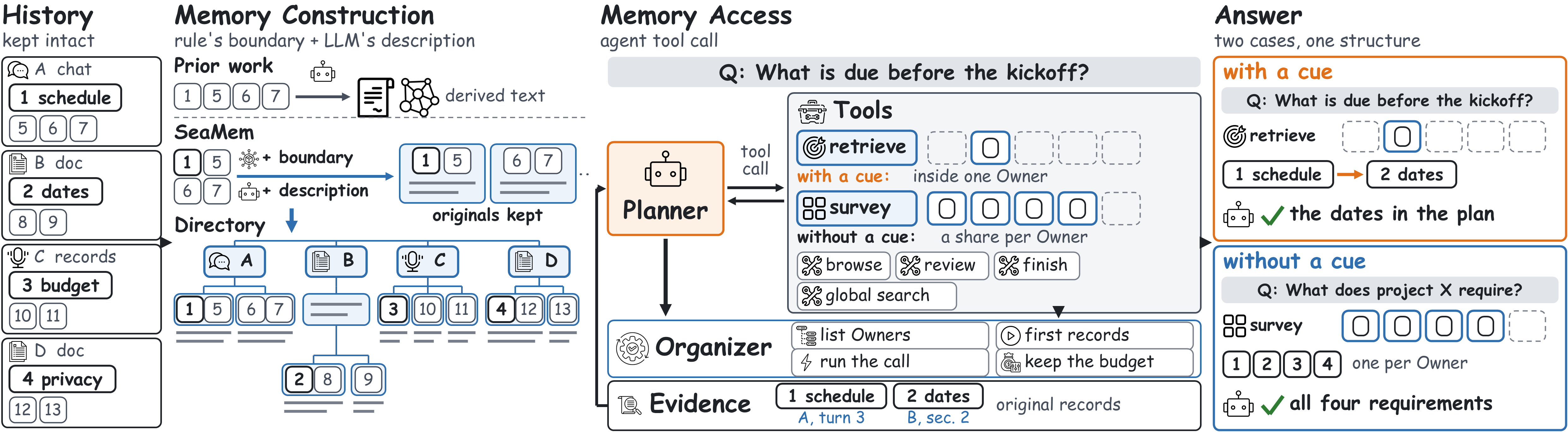}
\caption{\textbf{SeaMem: memory construction and memory access.} Construction (left) draws Owner boundaries by fixed rules before any question is seen; the model writes one description of at most 200 words per Owner. A parent Owner holds a description only, and records sit in its children; the directory lists them all. Access (middle) is one tool-calling loop for every question: the Planner, the only component that decides, chooses an action for at most twelve rounds; the Organizer, fixed code without a model call, lists Owners, delivers the first records, runs each call and keeps the budget; the Reader answers from the admitted original records, with descriptions beside them and never in their place. The two cases of Section~\ref{sec:1} (right) use the same structure through two tools: with a cue, \emph{retrieve} reads inside the one Owner the cue points to, and a record found there can point to the next; without a cue, \emph{survey} gives every Owner a share of the budget, and the Reader receives one record per Owner (Section~\ref{sec:3-2}).}\label{fig:arxiv-3}
\label{fig:system}
\end{figure*}

Like any memory, SeaMem has a construction stage, which decides what is stored, and an access stage, which decides what is read for a question (Figure~\ref{fig:arxiv-3}). One structure, the Owners, serves both. Construction keeps the history intact and organizes it into Owners (Section~\ref{sec:3-1}); access reads through them, by a structured read that gives every Owner a share of the budget and by a Planner that follows cues from one Owner to the next (Section~\ref{sec:3-2}). We write \emph{history} for everything a memory holds, \emph{source} for one conversation or document in it, \emph{record} for a span of its original text, and \emph{evidence} for the records delivered for a question.

\subsection{Memory Construction: Intact History and Owners}\label{sec:3-1}

\textbf{Intact history.} SeaMem stores the history itself, divided into records along boundaries it already has: a turn, or a paragraph-level segment. What reaches the answering model is a small set of these records, each an original span with its position, so that where a later record supersedes an earlier one the Reader sees the few records a cue retrieved and not every superseded record beside the current one.

\textbf{Owners.} An \emph{Owner} is a scope with a boundary and a description, built before any question is seen. Boundaries follow the organization the history already has (a session of a dialogue, a value of a field that records share, a run of sections of a document), with a lexical grouping where there is none. The description, of at most 200 words, is written once by the construction model. An Owner is read in three ways: it bounds a read, so that a required record competes only with the records of its own scope (Appendix~\ref{sec:a}); it is an entry in the directory shown to the model, so that parts of the history the question does not resemble remain visible; and it is the unit of reading budget (Section~\ref{sec:3-2}). We call the Owners that follow the history's own organization, with their descriptions and the reads built on them, the \emph{source-derived structure}. A parent Owner holds a description only, and records sit in its children. Descriptions accompany the original records and never replace them; related records in different Owners are linked as \emph{Families} (Appendix~\ref{sec:b}).

\subsection{Memory Access: Structured Read and Planner}\label{sec:3-2}

\textbf{Structured read.} When no cue points to the evidence, ranking cannot find it: a ranking over all records spends the budget where the matches to the question are densest. The \emph{structured read} allocates first and ranks second. Given an allowance of $B$ tokens over a set of Owners $\mathcal{O}$, each Owner receives a quota

\begin{equation}
k=\max\!\Big(1,\Big\lfloor \frac{B}{|\mathcal{O}|\cdot\bar t}\Big\rfloor\Big),
\tag{1}
\end{equation}

where $\bar t$ is the mean record length in tokens, and contributes its description and its $k$ best-matching records, or the records closest to its description when nothing matches. No model call is involved.

Every Owner in $\mathcal{O}$ thus receives a share, whatever the question resembles (Appendix~\ref{sec:b-3}). When the question does name its evidence, part of the budget goes to Owners that do not hold it; those reads are left to the Planner.

\textbf{Planner.} A cue that appears only during reading can be followed only by a reader that decides after it has read. The Planner, an LLM, works in rounds: it sees the question, the directory and the evidence admitted so far, and chooses to \emph{retrieve} the best matches inside chosen Owners, to \emph{survey} them with a structured read, to \emph{browse} an Owner's children, to \emph{review} admitted evidence, to run a single \emph{global search}, or to \emph{finish}. Retrieval inside an Owner is how a cue is followed; a survey is how coverage is requested, prompted by the directory, which lists the parts not yet read. The Planner cannot detect an invisible gap; it surveys when the question concerns the whole or the directory shows Owners it has not read, and the allocation, not the Planner, then gives each of them a share. Two fixed components surround it: the \textbf{Organizer} builds the directory, carries out the reads, delivers a few records of every field group before the first round (\emph{first delivery}) and admits original records under one budget, and the \textbf{Reader}, the same model, answers from the admitted records and the descriptions of their Owners (Appendix~\ref{sec:b} and Appendix~\ref{sec:c}).

\section{Experiments}\label{sec:4}

\subsection{Setup}\label{sec:4-1}

\textbf{Benchmarks.} We evaluate on two benchmarks of long histories. MemoryAgentBench \citep{hu2026evaluatinghu_evaluating_2026-1} tests four capabilities in ten tasks (2,071 questions over 124 histories of 65K to 1.48M tokens as evaluated; Table~\ref{tab:arxiv-c-2}): accurate retrieval (AR), test-time learning (TTL), long-range understanding (LRU) and selective forgetting (SF), weighted equally in Overall. BEAM \citep{tavakoli2025beam} tests ten abilities on 100 conversations of 100K to 10M tokens; we evaluate its three tiers up to 1M tokens (90 conversations, 1,800 questions). We group tasks by the two cases of Section~\ref{sec:1} (Table~\ref{tab:arxiv-1}), with one criterion: where the cue to the evidence lies. A task is \emph{lookup} if the question itself names what it needs, \emph{chained} if a record the question leads to names the next, and \emph{coverage} if the answer draws on records that neither the question nor any record read points to. Two tasks could be assigned to another type; assigning them the other way does not change the comparison of Section~\ref{sec:4-2} (Appendix~\ref{sec:c}, \emph{Evidence types}).

\begin{table}[t]
\centering
\caption{\textbf{Evidence types of the MemoryAgentBench tasks (with their number of questions) and of the BEAM abilities.} SH-QA and MH-QA are single-hop and multi-hop needle questions, Event event ordering in a novel, FC-SH and FC-MH single-hop and multi-hop fact consolidation, in which a later record supersedes an earlier one, MCC five classification tasks from stored labelled examples, Rec. recommendation, Summ. summarization and DetQA detective reasoning. Long conversational memory (LME, 300 questions) and BEAM's instruction following, preference following and abstention mix these types and are not grouped.}\label{tab:arxiv-1}
\small\setlength{\tabcolsep}{4pt}
\begin{tabular}{@{}p{0.16\linewidth}>{\raggedright\arraybackslash}p{0.35\linewidth}>{\raggedright\arraybackslash}p{0.41\linewidth}@{}}
\toprule
Type & MemoryAgentBench & BEAM \\
\midrule
Lookup & SH-QA (100), Event (500), FC-SH (100) & Information extraction, knowledge update, temporal reasoning \\
Chained & MH-QA (100), FC-MH (100) & (none) \\
Coverage & MCC (500), Rec. (200), Summ. (100), DetQA (71) & Summarization, event ordering, contradiction resolution, multi-hop reasoning \\
\bottomrule
\end{tabular}
\end{table}

\textbf{Systems.} We follow the agent types of MemoryAgentBench \citep{hu2026evaluatinghu_evaluating_2026-1} and keep its terms. We evaluate two plain reads of the raw history by the backbone model: \textbf{Long-context}, the benchmark's long-context agent, in which the backbone reads the most recent 262K tokens of the history in one call, and \textbf{BM25-45k}, a RAG agent, in which it reads the ten best 4,096-token chunks in one call. We reproduce two structure-augmented RAG agents, RAPTOR and HippoRAG 2, and four agentic memory systems, REMem, LightMem, A-MEM and Infini Memory, the last in its hybrid and agentic configurations, from their official implementations (Appendix~\ref{sec:c}). All systems in a comparison share one backbone: gpt-5.4-mini on MemoryAgentBench, gpt-5-mini and deepseek-flash for two further comparisons there (Appendix~\ref{sec:d}), and gpt-5-mini on BEAM, where the baselines are the benchmark's own implementations and one judge model scores all systems. Scores are means over up to three runs, and usage is each system's total model tokens, judging excluded (Appendix~\ref{sec:c} and Appendix~\ref{sec:d}).

\textbf{Reproduction.} Every reproduced system runs its official implementation, unchanged except for two compatibility patches to A-MEM, under one protocol through the benchmark's adapter: whatever the benchmark specifies follows its configuration, whatever the release leaves open keeps the release's defaults, and only the backbone is replaced (Appendix~\ref{sec:c}). Table~\ref{tab:arxiv-d-1} sets our Overall beside the scores published on gpt-5-mini for six configurations. On that backbone REMem and LightMem are at or above their published scores, RAPTOR and HippoRAG 2 are 5.7 and 5.3 points below, and Infini Memory is 8.4 and 9.1 points below. Its release fixes neither the final-answer prompt nor the form of the retrieval query, which the adapter supplies for every system alike (Appendix~\hyperref[sec:d-2]{D.2}). The protocol gives SeaMem no setting of its own: every system answers the same questions with the same backbone, scoring and judge, its visible answer cut to the benchmark's length limit, and SeaMem uses one set of values on every benchmark and backbone (Appendix~\ref{sec:c}). SeaMem was developed on MemoryAgentBench; BEAM is evaluated with the same values and no adjustment.

\subsection{Main Results}\label{sec:4-2}

\begin{table}[t]
\centering
\caption{\textbf{MemoryAgentBench on gpt-5.4-mini:} (a) capability scores (0 to 100); (b) evidence-type means and total tokens in millions. Every row is a mean over three runs, with the sample standard deviation. Lookup, Chained and Coverage average the tasks of each evidence type (Table~\ref{tab:arxiv-1}). Tokens are each system's total on the result path, judging excluded. Evidence-type means are computed per run and averaged. Best in bold, second best underlined (for Tokens, the fewest).}\label{tab:arxiv-2}
\small\setlength{\tabcolsep}{2pt}
{\small\textbf{MemoryAgentBench, gpt-5.4-mini}}\\[3pt]
{\small (a) Benchmark capabilities}\\[2pt]
\begin{adjustbox}{max width=\linewidth}
\begin{tabular}{@{}lccccc@{}}
\toprule
Method & AR & TTL & LRU & SF & Overall \\
\midrule
\multicolumn{6}{@{}l}{\emph{Long-context agent}} \\
Long-context & \underline{76.8}{\scriptsize$\pm$0.3} & 52.4{\scriptsize$\pm$0.9} & \textbf{59.7}{\scriptsize$\pm$1.4} & 48.0{\scriptsize$\pm$1.0} & \underline{59.2}{\scriptsize$\pm$0.8} \\
\midrule
\multicolumn{6}{@{}l}{\emph{RAG agent}} \\
BM25-45k & 74.4{\scriptsize$\pm$0.8} & \underline{52.7}{\scriptsize$\pm$0.2} & \underline{54.1}{\scriptsize$\pm$1.5} & 47.7{\scriptsize$\pm$0.3} & 57.2{\scriptsize$\pm$0.5} \\
\midrule
\multicolumn{6}{@{}l}{\emph{Structure-augmented RAG agents}} \\
RAPTOR & 52.9{\scriptsize$\pm$0.5} & 18.5{\scriptsize$\pm$1.3} & 39.5{\scriptsize$\pm$1.3} & 12.5{\scriptsize$\pm$0.5} & 30.9{\scriptsize$\pm$0.1} \\
HippoRAG 2 & 62.2{\scriptsize$\pm$2.5} & 51.9{\scriptsize$\pm$0.4} & 42.6{\scriptsize$\pm$5.9} & 25.0{\scriptsize$\pm$2.5} & 45.4{\scriptsize$\pm$2.7} \\
\midrule
\multicolumn{6}{@{}l}{\emph{Agentic memory agents}} \\
REMem & 76.2{\scriptsize$\pm$0.1} & 32.0{\scriptsize$\pm$5.6} & 26.4{\scriptsize$\pm$3.5} & 28.7{\scriptsize$\pm$4.3} & 40.8{\scriptsize$\pm$1.9} \\
LightMem & 58.2{\scriptsize$\pm$2.1} & 43.3{\scriptsize$\pm$2.4} & 21.5{\scriptsize$\pm$5.8} & 28.5{\scriptsize$\pm$4.8} & 37.9{\scriptsize$\pm$1.1} \\
A-MEM & 55.7{\scriptsize$\pm$0.0} & 51.5{\scriptsize$\pm$0.7} & 52.9{\scriptsize$\pm$1.0} & 19.3{\scriptsize$\pm$1.4} & 44.9{\scriptsize$\pm$0.1} \\
Infini-H & 56.8{\scriptsize$\pm$1.1} & 51.7{\scriptsize$\pm$0.5} & 31.3{\scriptsize$\pm$2.5} & \underline{50.2}{\scriptsize$\pm$6.4} & 47.5{\scriptsize$\pm$2.2} \\
Infini-A & 57.4{\scriptsize$\pm$1.1} & 49.7{\scriptsize$\pm$0.6} & 32.1{\scriptsize$\pm$2.3} & 46.2{\scriptsize$\pm$5.5} & 46.3{\scriptsize$\pm$2.0} \\
\textbf{SeaMem (ours)} & \textbf{81.0}{\scriptsize$\pm$1.0} & \textbf{54.8}{\scriptsize$\pm$1.2} & 53.4{\scriptsize$\pm$0.9} & \textbf{64.0}{\scriptsize$\pm$0.9} & \textbf{63.3}{\scriptsize$\pm$0.6} \\
\bottomrule
\end{tabular}
\end{adjustbox}

\vspace{4pt}
{\small (b) Evidence types and total tokens (M)}\\[2pt]
\begin{adjustbox}{max width=\linewidth}
\begin{tabular}{@{}lcccc@{}}
\toprule
Method & Lookup & Chained & Coverage & Tokens \\
\midrule
\multicolumn{5}{@{}l}{\emph{Long-context agent}} \\
Long-context & \underline{81.5}{\scriptsize$\pm$1.5} & \underline{46.0}{\scriptsize$\pm$1.0} & \textbf{56.0}{\scriptsize$\pm$1.2} & 441.1{\scriptsize$\pm$0.1} \\
\midrule
\multicolumn{5}{@{}l}{\emph{RAG agent}} \\
BM25-45k & 79.3{\scriptsize$\pm$0.2} & 44.5{\scriptsize$\pm$1.3} & 53.4{\scriptsize$\pm$0.8} & \underline{94.5}{\scriptsize$\pm$0.0} \\
\midrule
\multicolumn{5}{@{}l}{\emph{Structure-augmented RAG agents}} \\
RAPTOR & 46.6{\scriptsize$\pm$0.2} & 29.0{\scriptsize$\pm$1.7} & 29.0{\scriptsize$\pm$0.4} & \textbf{86.6}{\scriptsize$\pm$0.2} \\
HippoRAG 2 & 56.8{\scriptsize$\pm$4.2} & 36.0{\scriptsize$\pm$1.0} & 47.3{\scriptsize$\pm$3.0} & 162.9{\scriptsize$\pm$12.2} \\
\midrule
\multicolumn{5}{@{}l}{\emph{Agentic memory agents}} \\
REMem & 72.4{\scriptsize$\pm$2.9} & 41.0{\scriptsize$\pm$1.0} & 29.2{\scriptsize$\pm$4.2} & 229.9{\scriptsize$\pm$7.2} \\
LightMem & 56.0{\scriptsize$\pm$1.7} & 34.5{\scriptsize$\pm$1.8} & 32.4{\scriptsize$\pm$2.3} & 103.2{\scriptsize$\pm$7.4} \\
A-MEM & 54.6{\scriptsize$\pm$1.6} & 32.5{\scriptsize$\pm$0.9} & 52.2{\scriptsize$\pm$0.5} & 305.2{\scriptsize$\pm$16.0} \\
Infini-H & 58.6{\scriptsize$\pm$2.5} & 41.8{\scriptsize$\pm$2.8} & 41.5{\scriptsize$\pm$1.4} & 333.2{\scriptsize$\pm$6.1} \\
Infini-A & 58.4{\scriptsize$\pm$2.5} & 39.8{\scriptsize$\pm$2.8} & 40.9{\scriptsize$\pm$0.9} & 299.7{\scriptsize$\pm$6.8} \\
\textbf{SeaMem (ours)} & \textbf{90.4}{\scriptsize$\pm$0.7} & \textbf{55.5}{\scriptsize$\pm$0.9} & \underline{54.1}{\scriptsize$\pm$0.8} & 230.1{\scriptsize$\pm$4.4} \\
\bottomrule
\end{tabular}
\end{adjustbox}
\end{table}

\textbf{MemoryAgentBench.} SeaMem has the highest Overall, 63.3 \ensuremath{\pm} 0.6 (Table~\ref{tab:arxiv-2}): 4.1 points above long-context reading at about half its tokens, 6.1 above BM25-45k and 15.8 above the strongest memory system. The lead comes from where a cue exists: SeaMem is ahead of every system on lookup tasks (90.4 against 81.5 for long-context reading) and on chained tasks (55.5 against 46.0), most of all on fact consolidation (95.3 against 75.0 on the single-hop task). On coverage tasks, where no cue exists, SeaMem is 1.9 points below long-context reading (54.1 against 56.0). On Overall, every memory system scores below both plain reads. On gpt-5-mini and deepseek-flash, where only memory systems were run, SeaMem leads them all: 60.7 against 55.6 for Infini-A (Figure~\ref{fig:arxiv-1}, Table~\ref{tab:arxiv-d-3}) and 56.8 against 47.7 (Table~\ref{tab:arxiv-d-4}).

\begin{table}[t]
\centering
\caption{\textbf{BEAM (gpt-5-mini):} average over ten abilities at three history lengths. 20, 35 and 35 conversations, twenty questions each; scores averaged within conversation, then within ability, then over abilities. Long-context, RAG and LIGHT are the benchmark's implementations on the same backbone. Per-ability scores in Table D.9. One run per system. Best in bold, second best underlined.}\label{tab:arxiv-3}
\small\setlength{\tabcolsep}{4pt}
{\small\textbf{BEAM, gpt-5-mini}}\\[3pt]
\begin{adjustbox}{max width=\linewidth}
\begin{tabular}{lrrr}
\toprule
System & 100K & 500K & 1M \\
\midrule
Long-context & \underline{0.52} & 0.35 & 0.38 \\
RAG & 0.44 & 0.45 & \underline{0.48} \\
LIGHT & 0.47 & \underline{0.46} & \underline{0.48} \\
\textbf{SeaMem} & \textbf{0.54} & \textbf{0.54} & \textbf{0.52} \\
\bottomrule
\end{tabular}
\end{adjustbox}
\end{table}

\textbf{BEAM.} SeaMem has the highest average at every length and remains flat as the history grows tenfold (0.54, 0.54, 0.52; Table~\ref{tab:arxiv-3}), while long-context reading falls from 0.52 to 0.35 and 0.38 once it must truncate. Paired by conversation, the 95\% bootstrap interval of SeaMem's margin over every baseline excludes zero at 500K and 1M; at 100K, where long-context reading still holds the whole conversation, the two are level (Table~\ref{tab:arxiv-d-10}). SeaMem is ahead on coverage abilities, most of it on contradiction resolution, and level on lookup abilities (Table~\ref{tab:arxiv-d-9}, Appendix~\ref{sec:c}).

\subsection{Ablation Study}\label{sec:4-3}

Table~\ref{tab:arxiv-4} removes one part of SeaMem at a time, one run per row. We read a difference as an effect when its 95\% paired interval over questions excludes zero (Table~\ref{tab:arxiv-d-6}), and Appendix~\hyperref[sec:d-4]{D.4} gives the variation between runs.

\begin{table}[t]
\centering
\caption{\textbf{Ablations on MemoryAgentBench (gpt-5.4-mini).} \emph{w/o structure} removes the source-derived structure: it keeps lexical scopes only, with no source-derived Owners, descriptions, structured read or first delivery of groups. \emph{w/o Owners} replaces every scoped read by a read over the whole history with the same scorer and budget. \emph{w/o Planner} is one structured read followed by one Reader call. Every row is one run; SeaMem is the one of its three runs whose Overall is closest to their mean (Table~\ref{tab:arxiv-2}). All configurations are in Tables~\ref{tab:arxiv-d-5} and~\ref{tab:arxiv-d-7}. Best in bold, second best underlined.}\label{tab:arxiv-4}
\small\setlength{\tabcolsep}{4pt}
{\small\textbf{Ablations, MemoryAgentBench, gpt-5.4-mini}}\\[3pt]
{\small (a) Benchmark capabilities}\\[2pt]
\begin{adjustbox}{max width=\linewidth}
\begin{tabular}{@{}lccccc@{}}
\toprule
Configuration & AR & TTL & LRU & SF & Overall \\
\midrule
\textbf{SeaMem} & \textbf{81.8} & \underline{53.4} & \underline{53.4} & \underline{63.5} & \textbf{63.0} \\
w/o structure & 78.7 & 50.6 & 45.7 & \textbf{67.0} & 60.5 \\
w/o Owners & 79.1 & 52.3 & 50.1 & 53.5 & 58.7 \\
w/o Planner & \underline{80.3} & \textbf{53.6} & \textbf{56.5} & 52.0 & \underline{60.6} \\
\bottomrule
\end{tabular}
\end{adjustbox}

\vspace{4pt}
{\small (b) Evidence types}\\[2pt]
\begin{adjustbox}{max width=\linewidth}
\begin{tabular}{@{}lcccc@{}}
\toprule
Configuration & Lookup & Chained & Coverage & Overall \\
\midrule
\textbf{SeaMem} & \textbf{90.9} & \underline{55.0} & \underline{53.4} & \textbf{63.0} \\
w/o structure & 89.1 & \textbf{58.5} & 48.1 & 60.5 \\
w/o Owners & 90.2 & 43.0 & 51.2 & 58.7 \\
w/o Planner & \underline{90.7} & 44.0 & \textbf{55.1} & \underline{60.6} \\
\bottomrule
\end{tabular}
\end{adjustbox}
\end{table}

\textbf{Owners.} Owners matter because a follow-up read is useful only if it is confined. Without scopes the Planner still follows the cue, but each read ranks the whole history again, and the record the cue points to competes with every similar record from other sources. Chained tasks therefore lose the most (43.0 against 55.0), while lookup, which needs one read, is unaffected. Family links alone change no task beyond its paired interval (Tables~\ref{tab:arxiv-d-6} and~\ref{tab:arxiv-d-7}).

\textbf{Planner.} The Planner matters where the evidence is named by a record already read. A single read delivers only what the question matches: on multi-hop fact consolidation the answer reaches the Reader on 11 of 100 questions without the Planner, against 44 to 50 with it, and the score falls from 32.0 to 9.0. Where both hops can be matched from the question, as on the multi-hop needle task, it is not needed (79.0 against 78.0). Where no cue exists it has nothing to follow: the single read is no lower on coverage tasks and is higher on BEAM, which has no chained ability (Table~\ref{tab:arxiv-d-9}).

\textbf{Source-derived structure.} The structure matters where nothing points to the evidence, because coverage must then come from allocation. Without it coverage tasks fall (48.1 against 53.4) while lookup stays level and chained tasks are not lower; on classification the Reader's evidence holds no stored example of the correct label on 41 of 500 questions, against 16 to 20 with it. A control at one reading budget, without the Planner, isolates the mechanism (Table~\ref{tab:arxiv-7}). On summarization the question names no content, so one ranking over the records of the same Owners has nothing to order by and reads the book from its start (26.4); giving every Owner its share reaches the level of long-context reading (41.3 against 41.4). The gain comes from the share and the descriptions: equal-length scopes do as well as source-derived ones (36.8 against 36.2, both without descriptions), and descriptions add 5.1 points. The share has the cost Section~\ref{sec:3-2} predicts: where questions name their evidence, as on long conversational memory, the pooled ranking is higher (72.3 against 65.0), and the Planner recovers most of it (71.7).

\textbf{Complementary parts.} The removals fall on different evidence types because the parts divide the work: the Planner serves chained questions, the structured read serves coverage, Owners serve both, as the scope of a follow-up read and as the unit of a share, and lookup needs little of either. The parts also share one reading budget, to which we attribute the gains of some removals on other types: the Planner's rounds are a cost on a coverage question, and the shares given to every Owner are a cost on a question whose cue points to one scope. A memory cannot know the type of a question in advance, so the mix of types is the criterion, and on it the full system is the highest in Table~\ref{tab:arxiv-4} and is lowest on no type.

\section{Discussion}\label{sec:5}

\textbf{Decomposition of the margin.} Table~\ref{tab:arxiv-5} decomposes SeaMem's margin over long-context reading by task, with the removal under which each task's score falls beyond its paired interval. The two fact consolidation tasks carry 4.0 of the 4.1-point margin; the other eight tasks nearly cancel (+1.8 against $-$1.7, the latter almost all on detective reasoning and summarization). The margin does not rest on the equal weighting of capabilities in Overall: averaged over questions, SeaMem scores 73.3 against 69.1, and 74.3 against 71.3 without the two fact consolidation tasks. Of the tasks that lead, multi-hop fact consolidation is lost without Owners or the Planner, event ordering and classification without the source-derived structure, and recommendation without Owners; single-hop fact consolidation and the multi-hop needle task survive every removal. The loss on detective reasoning survives every removal too and is the cost of reading a small part of the history.

\begin{table}[t]
\centering
\caption{\textbf{SeaMem minus long-context reading by task (gpt-5.4-mini).} The two scores, their difference in points and its contribution (Contrib.) to the Overall margin of 4.1 (the four AR tasks weigh 1/16 each, the other six 1/8); $\uparrow$: higher is better. \emph{Lost without}: the removal of Table~\ref{tab:arxiv-4} or Table~\ref{tab:arxiv-d-7} under which the task falls beyond its 95\% paired interval (Table~\ref{tab:arxiv-d-6}); S: source-derived structure, O: Owners, P: Planner.}\label{tab:arxiv-5}
\label{tab:5}
\small\setlength{\tabcolsep}{3pt}
{\small\textbf{MemoryAgentBench, gpt-5.4-mini: margin over long-context by task}}\\[3pt]
\begin{adjustbox}{max width=\linewidth}
\begin{tabular}{@{}llrrl@{}}
\toprule
Task & \shortstack[l]{SeaMem /\\Long-context $\uparrow$} & Diff. $\uparrow$ & Contrib. $\uparrow$ & \shortstack[l]{Lost\\without} \\
\midrule
FC-SH {\scriptsize(lookup)} & 95.3 / 75.0 & +20.3 & +2.54 & -- \\
FC-MH {\scriptsize(chained)} & 32.7 / 21.0 & +11.7 & +1.46 & O, P \\
Rec. {\scriptsize(coverage)} & 19.3 / 14.9 & +4.4 & +0.55 & O \\
Event {\scriptsize(lookup)} & 87.4 / 79.4 & +8.0 & +0.50 & S \\
MH-QA {\scriptsize(chained)} & 78.3 / 71.0 & +7.3 & +0.46 & -- \\
LME {\scriptsize(mixed)} & 70.0 / 66.9 & +3.1 & +0.19 & S, P \\
MCC {\scriptsize(coverage)} & 90.3 / 89.8 & +0.5 & +0.06 & S \\
SH-QA {\scriptsize(lookup)} & 88.3 / 90.0 & $-$1.7 & $-$0.11 & -- \\
Summ. {\scriptsize(coverage)} & 38.7 / 41.4 & $-$2.7 & $-$0.34 & S, O \\
DetQA {\scriptsize(coverage)} & 68.1 / 77.9 & $-$9.8 & $-$1.23 & -- \\
\bottomrule
\end{tabular}
\end{adjustbox}
\end{table}

\textbf{Delivery where a cue exists.} On lookup and chained tasks the lead comes from narrow delivery, not from finding more. Under long-context reading the reference answer is in context on all 100 single-hop fact consolidation questions, yet it answers 76; SeaMem's Reader receives 58 tokens of evidence on average and is right on 96\% of the questions where the answer is among them (Table~\ref{tab:arxiv-6}). More of the history puts superseded records beside the current one; a few records with their positions do not. A control shows that this needs nothing of SeaMem beyond the records themselves: the ten best-matching original records by lexical score alone, with no Owners, descriptions or Planner, answer 95 of the 100 questions, against 76 for both long-context reading and BM25-45k (Table~\ref{tab:arxiv-6}), which read the same history in a 262K-token window and in 4,096-token chunks. The single-hop lead thus comes from the size of the delivered unit and needs no part of the structure. On the multi-hop task, long-context reading has the answer in context on 97\% of questions and answers 20.6\% of those correctly; SeaMem delivers it on 50\% with 189 tokens of evidence and answers 64\% of those correctly. The visible gap must be closed first, and the Planner closes it on 44 to 50 questions where the single read and the control both deliver the answer on 11 and answer 9 correctly (Section~\ref{sec:4-3}). Narrow delivery is a property of the intact history, not of one part: single-hop fact consolidation stays between 94.0 and 96.0 in every ablated configuration (Table~\ref{tab:arxiv-d-5}).

\begin{table}[t]
\centering
\caption{\textbf{Whether the reference answer reached the answering call (gpt-5.4-mini).} Delivered: share of questions (\%) whose evidence holds the reference answer (for MCC, a stored example with the correct label). Right if delivered: accuracy (\%) on those questions. Tokens: mean evidence per question in the answering call, question and instructions excluded. Every row is one run; SeaMem is the run of Table 4. $\uparrow$: higher is better; $\downarrow$: lower is better. Per task, best in bold, second best underlined. \emph{Top-10 records} is a control: the ten best-matching original records by lexical score over the whole history, with no Owners, descriptions or Planner; on fact consolidation the structured read without the Planner delivers the same ten records, so the two rows coincide. Undelivered questions, all configurations and the single-hop needle task are in Table D.11.}\label{tab:arxiv-6}
\label{tab:6}
\small\setlength{\tabcolsep}{5pt}
{\small\textbf{MemoryAgentBench, gpt-5.4-mini: answer delivery}}\\[3pt]
\begin{adjustbox}{max width=\linewidth}
\begin{tabular}{@{}lrrr@{}}
\toprule
Configuration & Delivered $\uparrow$ & Right if delivered $\uparrow$ & Tokens $\downarrow$ \\
\midrule
\multicolumn{4}{@{}l}{\emph{Single-hop fact consolidation (FC-SH)}} \\
\quad SeaMem & \underline{99.0} & \textbf{96.0} & \textbf{58} \\
\quad w/o Planner & \underline{99.0} & \textbf{96.0} & \underline{143} \\
\quad Top-10 records & \underline{99.0} & \textbf{96.0} & \underline{143} \\
\quad BM25-45k & 96.0 & \underline{79.2} & 42,788 \\
\quad Long-context & \textbf{100.0} & 76.0 & 262,000 \\
\midrule
\multicolumn{4}{@{}l}{\emph{Multi-hop fact consolidation (FC-MH)}} \\
\quad SeaMem & 50.0 & \textbf{64.0} & \underline{189} \\
\quad w/o Planner & 11.0 & \underline{45.5} & \textbf{147} \\
\quad Top-10 records & 11.0 & \underline{45.5} & \textbf{147} \\
\quad BM25-45k & \underline{58.0} & 25.9 & 42,812 \\
\quad Long-context & \textbf{97.0} & 20.6 & 262,000 \\
\midrule
\multicolumn{4}{@{}l}{\emph{Classification (MCC)}} \\
\quad SeaMem & \underline{96.2} & \underline{93.3} & \textbf{472} \\
\quad w/o Planner & 95.4 & \textbf{93.9} & \underline{2,701} \\
\quad BM25-45k & \textbf{100.0} & 89.4 & 42,150 \\
\quad Long-context & \textbf{100.0} & 91.2 & 106,448 \\
\bottomrule
\end{tabular}
\end{adjustbox}
\end{table}

\textbf{Allocation where no cue exists.} On coverage tasks a share for every part replaces reading everything. Where no cue exists a missing record cannot be searched for, and the Planner cannot tell that it is missing. On multi-hop fact consolidation, where a cue exists, the Planner declares its evidence sufficient on 94\% of the questions whose answer was delivered and on 48\% of those where it was not; on classification it does so on every question of both groups (Table~\ref{tab:arxiv-d-8}). What nothing points to must therefore be guaranteed by allocation, and the structured read does this without a model call. It is enough: on summarization it reaches the level of long-context reading (41.3 against 41.4), and on the four coverage tasks the single read scores 55.1 against 56.0. On BEAM summarization the single read scores 0.54, 0.64 and 0.61 against 0.37, 0.50 and 0.45 for the full system (Table~\ref{tab:arxiv-d-9}).

\begin{table}[t]
\centering
\caption{\textbf{Ablations of the structured read (MemoryAgentBench, gpt-5.4-mini; no Planner; one read of at most 32,768 tokens, then one Reader call; one run each).} \emph{Structured read} (ours) is the \emph{w/o Planner} row of Table~\ref{tab:arxiv-4}: every Owner receives a share of the allowance and contributes its description and its best-matching records. \emph{w/o descriptions} removes the descriptions. \emph{w/o Owner boundaries} replaces the Owners by equal-length scopes, without descriptions. \emph{w/o per-Owner share} keeps the Owners and their descriptions but ranks their records in one pool, so that the allowance goes where the matches are densest. Coverage is the mean of the four tasks, on which every configuration was run; $\uparrow$: higher is better, best in bold, second best underlined. On summarization the question names no content, so the pooled read takes the records in source order from the start of the book (Appendix~\ref{sec:b-3}).}\label{tab:arxiv-7}
\label{tab:7}
\small\setlength{\tabcolsep}{2.5pt}
{\small\textbf{Ablations of the structured read, MemoryAgentBench, gpt-5.4-mini}}\\[3pt]
\begin{adjustbox}{max width=\linewidth}
\begin{tabular}{@{}>{\raggedright\arraybackslash}p{0.33\linewidth}rrrrr@{}}
\toprule
Configuration & MCC$\uparrow$ & Rec.$\uparrow$ & Summ.$\uparrow$ & DetQA$\uparrow$ & Coverage$\uparrow$ \\
\midrule
Structured read & 89.6 & \underline{17.7} & \textbf{41.3} & \underline{71.8} & \textbf{55.1} \\
w/o descriptions & 90.2 & \textbf{18.6} & 36.2 & \textbf{74.7} & \underline{54.9} \\
w/o Owner boundaries & \textbf{91.4} & 13.3 & \underline{36.8} & \underline{71.8} & 53.3 \\
w/o per-Owner share & \underline{91.0} & 15.8 & 26.4 & \underline{71.8} & 51.3 \\
\bottomrule
\end{tabular}
\end{adjustbox}
\end{table}

\section{Conclusion}\label{sec:6}

Memory systems have aimed to expose more of the history to the model. We find that what determines the answer is which original records reach it. SeaMem therefore keeps the history intact, organizes it into Owners, and uses them to read precisely inside a scope, to follow cues across scopes, and to give every scope a share of the reading budget. It reaches the highest Overall on MemoryAgentBench at about half the tokens of long-context reading and the highest average on BEAM up to 1M tokens. Where a cue exists, delivering a few original records gives higher accuracy than long-context reading; where none exists, a share for every part of the history recovers evidence that cue-following misses.

\section*{Limitations}

Where no cue exists SeaMem trails long-context reading on detective reasoning by 9.8 points, and on BEAM it is the lowest of four systems on summarization and weak on abstention. The control that isolates the per-Owner share is on one task, summarization, in one run; on classification any read of that size is saturated, and on detective reasoning the share makes no difference. Descriptions are model-written text of up to 200 words per Owner; on summarization they add 5.1 points beyond the share. The structured read covers the Owners that were selected, so a history with more sources than the directory lists is covered only as far as the Planner opens them. The Planner runs on every question. On coverage questions, which need only the structured read, it reads more than twice what the single read does without adding accuracy, and on BEAM the single read is higher; deciding per question whether to plan is left to future work. The Planner cannot tell when evidence that nothing points to is missing (Appendix~\hyperref[sec:d-5]{D.5}). Multi-hop fact consolidation remains low in absolute terms (32.7), and Family links change what is read but not the scores. The lead on single-hop fact consolidation is present in every ablated configuration: it comes from delivering a few small original records and is supported by the analysis of Section~\ref{sec:5}, not by a removal. That analysis concerns SeaMem's own Planner on one backbone and two tasks, and the ablations are single runs. The reproduced systems keep their published pipelines and retrieval settings and run on our backbones in place of theirs; REMem scores near zero on summarization under the official protocol because its retrieval is queried with a question that carries two demonstration summaries. Run counts differ between backbones (Appendix~\hyperref[sec:d-1]{D.1}), and on BEAM we use gpt-5.4, the judge of all our experiments, in place of the official one. Continuous ingestion, structure maintenance and memory revision are outside this study.

\section*{Ethical Considerations}

SeaMem stores an agent's history verbatim, so a deployment holds whatever personal or sensitive content that history contains, and access to the memory must be controlled as access to the history itself. Keeping original records also means that removing a source removes its content; the descriptions and links derived from it must be removed with it. Our experiments use two public benchmarks, involve no human participants and collect no new personal data. A full evaluation of one system consumes on the order of 10$^8$ model tokens (Table~\ref{tab:arxiv-2}); we report token totals for every system so that this cost can be compared.

\bibliography{SeaMem}

\appendix
\renewcommand{\thetable}{\thesection.\arabic{table}}

\section{Analysis}\label{sec:a}

\subsection{Ranking interference and scope restriction}\label{sec:a-1}

Fix a query $q$, a candidate set $V$ and a nonempty evidence set $E_q\subseteq V$ of size $m$. The set is an analytical reference, not an input to the system; if several sets can support an answer, the calculation concerns completion of this one. Consider reading one ranking in order. With distinct scores $s_q$ and $\tau=\min_{v\in E_q}s_q(v)$, exactly $m-1$ required records and $Z=\sum_{v\notin E_q}\mathbf 1\{s_q(v)>\tau\}$ other records precede the last required record, so its rank is

\begin{equation*}
T_V=m+Z.
\end{equation*}

For a scope $U\subseteq V$ with $E_q\subseteq U$, the same ranking restricted to $U$ gives $T_U=m+\sum_{v\in U\setminus E_q}\mathbf 1\{s_q(v)>\tau\}$, and the difference $T_V-T_U=\sum_{v\in V\setminus U}\mathbf 1\{s_q(v)>\tau\}$ is the number of excluded records that outrank the last required record: reading inside the scope removes exactly these competitors. The identity is pathwise: it needs no independence assumption and holds for any scope that retains $E_q$. If the scope omits part of $E_q$, reading inside it cannot complete the set. The identity counts records, not tokens or model calls.

\subsection{When a per-scope quota completes the evidence}\label{sec:a-2}

Let the selected Owners be $o_1,\dots,o_n$, let $E_i=E_q\cap o_i$, and let $T_i$ be the rank, inside $o_i$ alone, of the last record of $E_i$ (zero if $E_i$ is empty). A structured read with quota $k$ delivers all of $E_q$ exactly when $\max_i T_i\le k$, and it reads at most $nk$ records. A shared ranking over the same Owners must read $T_V=\sum_i N_i(\tau)$ records, where $N_i(\tau)$ is the number of records of $o_i$ scoring at least $\tau$. Since the last record of $E_i$ scores at least $\tau$, $T_i\le N_i(\tau)$ for every $i$: under the quota each Owner is charged for its own hardest required record, while under the shared ranking every Owner is charged for the hardest required record anywhere, and an Owner with many strong matches fills the ranking. Neither read dominates. When the evidence lies in one Owner, the quota spends $(n-1)k$ records on Owners that hold none of it, and ranking inside that Owner is cheaper; this is the read the Planner's retrieve action performs.

\section{Method Details}\label{sec:b}

\subsection{Records, Owners and descriptions}\label{sec:b-1}

\textbf{Records.} The source text is stored unchanged. Records follow declared turns where the source declares them and paragraph-level segmentation otherwise; each record is addressed by source identifier, character span and content hash, and every delivered record is checked against that hash.

\textbf{Source-derived Owners.} These are built by fixed rules, without a model call and without any question. (i) \emph{Session}: where the source declares sessions, each session is one Owner; a session boundary that would cut a record is an error, not a re-cut. (ii) \emph{Field group}: inside a session, or the whole source if it declares none, a field is accepted as a grouping key if at least 80\% of the records carry exactly one value of it, the number of distinct values lies between two and the smaller of 1,024 and half the number of records, and values average at least two records; if several fields qualify, the one with the highest coverage is taken. Each value is one Owner. (iii) \emph{Section}: a scope with no such field that is longer than 64,000 characters is cut into consecutive sections of at most that length in source order, at record boundaries. Every record belongs to exactly one Owner at each level, and a parent Owner is the union of its children.

\textbf{Lexical Owners.} Independently of the above, construction builds a lexical hierarchy over the records of a source: sparse TF-IDF features (word unigrams and bigrams, sublinear term frequency, at most 32,768 features) and seeded two-way splitting, attempted above 64 records with at least 8 records per child and rejected when the separation and cohesion criteria of Table~\ref{tab:arxiv-c-1} fail. The same procedure is applied inside any source-derived Owner larger than 64 records. Both organizations are listed in the directory and both can be read; a source with no declared organization, such as a stream of independent records, is served by the lexical Owners.

\textbf{Descriptions.} Each source-derived Owner carries a description written once by the construction model, before any question is seen. For a section of a document it is a chronological account of the section in at most 200 words that lists the people, places and objects acting in it, with no interpretation and no outside knowledge. For a group of records that share a field value it describes the shared property and the variation among the records, in 30 to 200 words depending on the size of the group. A lexical Owner is described by its top descriptor terms (at most 12). Descriptions are used to rank Owners for the directory and as the fallback ranking key of a structured read; when an Owner is read, its description is forwarded to the Reader beside the admitted originals, marked as derived text that the originals override. On a summarization question the Reader receives about ten such descriptions.

\textbf{Reproducibility.} Construction is seeded, and evaluation binds each query to a stored snapshot with its Owner assignments. The lexical splitting depends on the numerical environment, so identical seeds on different platforms can give different lexical Owners; a memory is queried in the environment in which it was built.

\subsection{Families}\label{sec:b-2}

\textbf{Construction.} The construction model extracts Claims, statements tied to a span of original text, from bounded batches of the source (at most 128 model calls per construction). The Organizer nominates up to 64 candidate Claim pairs and one review call proposes relations among them. The Organizer accepts a proposal only if it concerns a nominated pair of distinct Claims, names a supported relation kind (conjunctive join, same entity, supports, contradicts, supersedes, predicate alias), and both ends resolve to original text; a join additionally requires the value key of one end to equal the subject key of the other. Further links are instantiated at query time by the same exact-key rule when a read touches a matching Claim. Acceptance establishes that a link is well formed and source-grounded, not that the relation holds.

\textbf{At query time} a Family reaches the Planner in three ways. (i) When one end lies in the working evidence and the other is not yet read, the Family is listed with its kind and the subject, relation and value extracted at the other end (at most 24 per round); a listed handle stays valid for the rest of the query. (ii) The Owners of the other end become selectable. (iii) After each read, up to 24 Owners connected by any Family to the Owners just read are added to the directory, marked as Family neighbors. If the Planner names a Family in a request, the missing spans of both ends are admitted together or not at all, without searching their Owners. Nothing is read through a Family without a Planner choice.

\subsection{Reads and admission}\label{sec:b-3}

\textbf{Retrieval view.} Both reads rank against the content to be looked up, obtained from the prompt by fixed rules: text after a declared conversation or target delimiter where present, otherwise the prompt with leading framing and trailing task and format instructions removed. No model call is involved.

\textbf{Structured read.} For Owners $\mathcal O$ and allowance $B$ (capped at half the per-query token cap, 32,768 tokens), the quota is $k$ of Equation (1), capped by an equal split of the remaining record slots, and each Owner may use at most $B/|\mathcal O|$ tokens. Inside an Owner, records are ranked by BM25 against the retrieval view; if none matches, against the Owner's description; duplicates of an already selected text are skipped. If the quota and the token share cover the whole Owner, it is delivered in source order. The description and the selected records of one Owner are admitted as one group: records are taken in rank order until one no longer fits the share, and if not even the first fits beside the description, the group is deferred and consumes no budget. A root Owner is read through its children.

\textbf{Opening of a query.} The Organizer builds a directory holding the four lexical Owners that best match the retrieval view, the ten best-matching source-derived Owners, and up to four source roots, each root with an overview of its children and their descriptions. It admits the original records that the matched entries point to. If the directory lists field groups, it delivers for each up to three distinct best-matching records with the group's description, within one thirty-second of the token cap shared across the groups. During the first two rounds a retrieve also receives up to four matches from the whole source.

\textbf{Planner actions.} \emph{Retrieve} reads up to 16 new records ranked inside the chosen Owners; \emph{survey} is the structured read over chosen Owners; \emph{browse} lists the children of an Owner or a page of the directory; \emph{review} reopens stored evidence; \emph{global search} ranks the whole source and is available once, from the third round and after two distinct local attempts; \emph{finish} is accepted when it carries a nonempty answer and at least one original record has been admitted. A request that fails validation is returned to the Planner with the reason and counts as a round.

\textbf{Admission.} Per query at most 192 records, 65,536 tokens and 256,000 bytes of original text are admitted; one tenth of the token and byte caps and 16 record slots are held back until the global search has been used. A read that would exceed the remaining budget is refused, not truncated. A returned span that fails its hash check aborts the query.

\textbf{Without the Planner.} The Organizer takes the children of every source root (a root without children stands for itself), orders them by their best-matching record against the retrieval view and keeps the first ten; when the retrieval view is empty, as on summarization, it keeps all of them (5 to 51 per book). It issues one structured read with an allowance of 32,768 tokens over these Owners and passes the result to the Reader. In that run 138 of the 20,406 groups were deferred (0.7\%), all on five books of 24 to 51 Owners. In the three runs of the full system the Planner issued a structured read on 274 of the 300 summarization queries, and 305 of the 3,373 Owners it named were deferred in every such read, on 26 queries where the budget it asked for left under 1,400 tokens per Owner. In the single-read control of Table~\ref{tab:arxiv-7}, on summarization, a read that gives each scope a share takes the records closest to the scope's description, or its first records when there is none; the four reads deliver 26.2K, 28.8K, 29.4K and 20.3K tokens there. Every read is also subject to the record cap, which, not the allowance, bounds the reads on classification.

\subsection{Usage accounting}\label{sec:b-4}

Usage is provider-reported input plus output tokens. For SeaMem it counts the construction of each memory once, and the Planner and Reader calls on the path that produced each recorded answer once each; judge calls, retries that were not used and superseded attempts are excluded, and a call whose usage is unknown is kept as a conservative reservation, never as zero. Query-only figures exclude construction. A question that ends without an answer keeps its usage and is scored zero.

\subsection{Algorithms}\label{sec:b-5}

Algorithm 1 gives the construction of a memory and Algorithm 2 the answering of one question; the limits are those of Table C.1.

\providecommand{\Fn}[2]{\textsc{#1}(#2)}

\begin{algorithm*}[!t]
\caption{Memory construction}
\small
\begin{algorithmic}[1]
\Require source $S$ \Comment{one conversation or document}
\Ensure memory $M$
\State $V \gets \Fn{SourceUnits}{S}$ \Comment{original text, addressed and hashed}
\State $L \gets \Fn{LexicalOwners}{V}$ \Comment{seeded TF-IDF splitting}
\State $C \gets \Fn{ExtractClaims}{S}$ \Comment{construction model, at most 128 calls}
\State $F \gets \Fn{AcceptRelations}{\Fn{ReviewPairs}{\Fn{Nominate}{C}}}$ \Comment{at most 64 nominated pairs}
\State $G \gets \Fn{SourceOwners}{S, V}$ \Comment{sessions, field groups, sections; no model call}
\ForAll{$g \in G$ with more than 64 records}
  \State $G \gets G \cup \Fn{LexicalOwners}{\text{records}(g)}$
\EndFor
\State $D \gets \Fn{Describe}{G}$ \Comment{construction model, at most 200 words per Owner}
\State \Return $M = (S, V, L, G, D, C, F)$
\end{algorithmic}
\end{algorithm*}

\begin{algorithm*}[!t]
\caption{Answering a question}
\small
\begin{algorithmic}[1]
\Require question $q$, memory $M$
\Ensure answer
\State $R \gets \emptyset$ \Comment{admitted original records}
\State $\mathit{dir} \gets \Fn{Directory}{q}$ \Comment{4 lexical Owners, 10 source-derived Owners, roots with overviews of their children}
\State $R \gets R \cup \Fn{Admit}{\Fn{Matches}{\mathit{dir}}}$ \Comment{records that the directory entries match}
\State $R \gets R \cup \Fn{Admit}{\Fn{FirstDelivery}{\mathit{dir}}}$ \Comment{3 records of every field group}
\For{$\mathit{round} = 1, \dots, 12$}
  \State $a \gets \Fn{Planner}{q, \mathit{dir}, R, \Fn{ListedFamilies}{R}}$
  \If{$a = \textit{finish}$ and $\Fn{Accept}{a}$}
    \State \textbf{break}
  \ElsIf{$a = \textit{survey}(O, B)$}
    \State $R \gets R \cup \Fn{Admit}{\Fn{StructuredRead}{O, \min(B, 32{,}768)}}$
  \ElsIf{$a = \textit{retrieve}(O, \mathit{Fam})$}
    \State $R \gets R \cup \Fn{AdmitGroups}{\mathit{Fam}} \cup \Fn{Admit}{\Fn{TopK}{q, O, 16}}$
  \ElsIf{$a = \textit{global search}$}
    \State $R \gets R \cup \Fn{Admit}{\Fn{TopK}{q, V, 16}}$ \Comment{available once}
  \ElsIf{$a = \textit{browse}(O)$}
    \State $\mathit{dir} \gets \Fn{Children}{O}$
  \EndIf
  \State $\mathit{dir} \gets \mathit{dir} \cup \Fn{FamilyNeighbors}{O}$
\EndFor
\State \Return $\Fn{Reader}{q, R, \Fn{Descriptions}{R}, \text{candidate}(a)}$
\end{algorithmic}
\end{algorithm*}

\section{Settings}\label{sec:c}

\begin{table*}[!t]\centering\small
\begin{tabular}{@{}>{\raggedright\arraybackslash}p{0.21\textwidth}>{\raggedright\arraybackslash}p{0.76\textwidth}@{}}
\toprule
Setting & Value \\
\midrule
Construction, Planner, Reader & gpt-5.4-mini, medium reasoning effort, no sampling temperature set (main results); gpt-5-mini, medium reasoning effort, for the second backbone and for BEAM; deepseek-flash with thinking disabled \\
Judge & gpt-5.4 for every experiment in the paper, outside the query path: medium reasoning effort on MemoryAgentBench; temperature 0 on BEAM, where it replaces the benchmark's gpt-4.1-mini so that one judge scores all experiments, with the benchmark's prompts, scoring functions and aggregation unchanged \\
Tokenizer for budgets & o200k\_base \\
Lexical scorer & BM25, $k_1=1.2$, $b=0.75$; corpus statistics fixed before scope filtering \\
Lexical Owners & TF-IDF with English stop words, unigrams and bigrams, sublinear TF; two-way seeded KMeans; split above 64 records, at least 8 per child; minimum assignment similarity 0.05, ambiguity margin 0.01, centroid distance 0.05, cohesion gain 0.01 \\
Source-derived Owners & field accepted at 80\% coverage, 2 to min(1,024, half the records) values, at least 2 records per value; sections of at most 64,000 characters \\
Claims and Families & at most 128 construction calls and 64 nominated pairs per construction; at most 24 Families and 24 neighbor Owners listed per round \\
Planning rounds & at most 12 \\
Retrieve & at most 16 new records per action \\
Structured read & allowance at most 32,768 tokens per action \\
First delivery of field groups & 3 records per group; one thirty-second of the token cap in total \\
Directory & at the start: 4 lexical Owners, 10 source-derived Owners and up to 4 source roots with child overviews; afterwards up to 24 entries \\
Global search & once, from the third round, after two distinct local attempts \\
Admission caps & 192 records; 65,536 tokens; 256,000 bytes; one tenth of tokens and bytes and 16 slots reserved until the global search is used \\
Configured request limits & 272,000 input tokens and 65,536 completion tokens, the same for Planner and Reader \\
Retries & provider failures are resent under a fixed transport policy; content-filter refusals are terminal and scored zero \\
\bottomrule
\end{tabular}
\setcounter{table}{0}\caption{\textbf{Settings of the evaluated system.} Values used in every run of SeaMem reported in this paper.}\label{tab:arxiv-c-1}
\end{table*}

\textbf{Baselines.} Each reproduced system keeps its own construction and reading stages and its published retrieval settings; the shared adapter standardizes the history format, the reader interface and scoring. For systems whose public release has no MemoryAgentBench adapter, we wrote a thin adapter and fixed every unspecified choice by one set of rules applied to all systems. Whatever the benchmark specifies follows its official configuration: question templates, chunk size, the per-task answer length limit and the scoring functions, with gpt-5.4 as judge for the two judged tasks. Whatever the benchmark leaves open keeps the release's default settings (embedding model, memory-writing procedure); only the backbone is replaced. Because the backbones are reasoning models, the request leaves room for reasoning tokens and the visible answer is cut to the official length limit after it returns; provider and network failures are retried, and questions refused by the provider's content filter score zero in a fixed denominator. BM25-45k reads the ten best 4,096-token chunks of the raw history. Long-context reading keeps the most recent 262,000 tokens of the history: the configured input limit of 272,000 tokens (Table~\ref{tab:arxiv-c-1}) less 10,000 for the question and instructions. The benchmark's own long-context runs use the window of each backbone, 128K for GPT-4o-mini. RAPTOR and HippoRAG 2 run through the adapter code of the MemoryAgentBench repository (commit 455306d). RAPTOR uses text-embedding-3-small, a tree of at most three levels with at most ten clusters per level, and retrieves four nodes. HippoRAG 2 (reference repository at e37fba2) uses NV-Embed-v2, retrieves ten chunks and reads the top five. REMem (d87840b) uses NV-Embed-v2 with a retrieval beam and a top-$k$ of ten and at most three steps on the single-hop tasks and five elsewhere. Infini Memory (v0.3.6-rc1, 3375293) uses no vector encoder, a search limit of 50 and at most seven agentic iterations. LightMem (8449d57) uses NV-Embed-v2 over 512-token segments and retrieves twenty entries. A-MEM (ceffb86, with two compatibility patches: cosine distance in its vector store and a guard in link handling) uses all-MiniLM-L6-v2, its default encoder, retrieves ten notes with their linked neighbours, and decides each memory evolution over the five nearest notes. Every system receives the history in the benchmark's 4,096-token chunks.

\textbf{Fairness of the protocol.} Four properties of the protocol bear on whether it favours SeaMem. \emph{Same inputs and scoring.} In each comparison every system, SeaMem included, answers the same questions on a fixed denominator with the same backbone, the benchmark's scoring functions and the same judge, and its visible answer is cut to the benchmark's per-task length limit before scoring. The generation cap of a request is not shared: each system keeps that of its own code (65,536 tokens for SeaMem, Table~\ref{tab:arxiv-c-1}), since the cut is applied afterwards; a question refused by the provider's filter scores zero for whichever system it happens to. \emph{No tuning on one side.} The reproduced systems keep the defaults of their releases, and SeaMem uses the single set of values of Table~\ref{tab:arxiv-c-1} on both benchmarks and all three backbones, with no rule that depends on the task and no adjustment made for BEAM. Between backbones only the adapter differs: how leniently a model's output is parsed, and the truncation of an over-long description to the 200-word limit that already applies. \emph{Rules applied to every row.} The cut of summarization answers to the official 1,200 tokens was applied to every system after the answers were produced; it lowered SeaMem's summarization score by 3.3 points on average over its three runs, long-context reading's by 3.2 and BM25-45k's by 1.5. Final answers are extracted with one tolerant rule for every system before exact match. \emph{No larger budget.} On gpt-5.4-mini SeaMem's total of 230M tokens on MemoryAgentBench is about half that of long-context reading and below those of A-MEM and Infini Memory, and above those of RAPTOR, BM25-45k, LightMem and HippoRAG 2 (Table~\ref{tab:arxiv-2}); the plain reads are given 45K and 262K tokens per question. What the protocol does not remove is stated where it applies: the provider's filter stops a different, small number of calls for each system (Appendix~\hyperref[sec:d-2]{D.2}), and SeaMem was developed on MemoryAgentBench, which is why BEAM is evaluated with the same values.

\textbf{Scoring.} Each task keeps the benchmark's metric (substring exact match for the needle, event and fact consolidation tasks; exact label match for classification; the benchmark's judge-based scores for long conversational memory and summarization; recall at 5 for recommendation; exact match for detective reasoning). The four capability scores are equal-weight means of their tasks, with the five classification tasks first averaged into MCC, and Overall is the mean of the four capabilities.

\textbf{Benchmark statistics.} Table~\ref{tab:arxiv-c-2} gives the size of MemoryAgentBench as evaluated; BEAM's is in the caption of Table 3. On BEAM the benchmark's converter cuts each session into turns; each turn is one source that keeps its session and time, and Owners are built inside sources as on MemoryAgentBench.

\textbf{Evidence types.} Table~\ref{tab:arxiv-1} assigns each task to one evidence type. BEAM's multi-hop reasoning questions aggregate records from several sessions, and none requires one record to identify the next, so the ability is coverage under our criterion and no BEAM ability is chained. Instruction following and preference following test the application of a stored instruction or preference, and abstention has no supporting evidence. Two assignments could be made the other way: classification (MCC) finds its stored examples by their resemblance to the input, which would make it lookup, and contradiction resolution on BEAM concerns statements about one entity. With classification counted as lookup, SeaMem scores 90.3 on lookup tasks against 83.6 for long-context reading and 42.0 against 44.7 on the remaining coverage tasks: it is still ahead on lookup and behind on coverage, as in Section 4.2. On BEAM, SeaMem is level with the best baseline on lookup abilities (0.55, 0.50 and 0.45 against 0.56, 0.45 and 0.45 at the three lengths); its largest margins are on contradiction resolution and event ordering, and it is the lowest of the four systems on summarization (Table~\ref{tab:arxiv-d-9}); without contradiction resolution the coverage abilities are behind long-context reading at 100K (0.46 against 0.50) and ahead of every baseline at 500K and 1M.

\begin{table}[t]
\centering
\setcounter{table}{1}\caption{\textbf{MemoryAgentBench as evaluated: 2,071 questions over 124 histories.} SH-QA and MH-QA are single-hop and multi-hop needle questions, LME long conversational memory, Event event ordering in a novel, MCC five classification tasks from stored labelled examples, DetQA detective reasoning, and FC-SH and FC-MH single-hop and multi-hop fact consolidation, in which later facts supersede earlier ones.}\label{tab:arxiv-c-2}
\small\setlength{\tabcolsep}{4pt}
\begin{tabular}{@{}>{\raggedright\arraybackslash}p{0.29\linewidth}>{\raggedright\arraybackslash}p{0.24\linewidth}>{\raggedright\arraybackslash}p{0.19\linewidth}>{\raggedright\arraybackslash}p{0.17\linewidth}@{}}
\toprule
Capability & Tasks & Questions & History (tokens) \\
\midrule
Accurate retrieval (AR) & SH-QA, MH-QA, LME, Event & 100, 100, 300, 500 & 202K to 736K \\[3pt]
Test-time learning (TTL) & MCC, Rec. & 500, 200 & 103K to 1.48M \\[3pt]
Long-range understanding (LRU) & Summ., DetQA & 100, 71 & 65K to 736K \\[3pt]
Selective forgetting (SF) & FC-SH, FC-MH & 100, 100 & 268K \\
\bottomrule
\end{tabular}
\end{table}

\section{Additional Results}\label{sec:d}

\phantomsection\label{sec:d-1}\textbf{D.1. Run counts.} On gpt-5.4-mini every cell of Tables~\ref{tab:arxiv-2} and~\ref{tab:arxiv-d-2} is a mean of three runs; on gpt-5-mini and deepseek-flash every cell is one run. REMem's summarization answers on gpt-5.4-mini summarize a demonstration instead of the target book: the benchmark's summarization question carries two demonstration summaries (2,530 tokens on average, between 1,337 and 3,591), REMem's retrieval tool is queried with the full question, and it returns 38 nodes on average holding about 700 tokens of the target book. The run follows the official protocol. Table~\ref{tab:arxiv-d-1} lists, for the systems we reproduce, the scores that the authors of Infini Memory report on gpt-5-mini (Ji et al., 2026, their Table 1), beside the Overall of our runs; they are a reference and are not ranked against our rows. In the evaluation of MemoryAgentBench by its authors, on GPT-4o-mini, the best of ten memory systems is level with BM25 (41.6 against 41.5) and the rest are more than ten points below it (Hu et al., 2026, their Table 3). Infini Memory is discussed in Appendix D.2.

\phantomsection\label{sec:d-2}\textbf{D.2. Reproduction of Infini Memory.} Infini Memory is the one reproduced system that scores far below the figures its authors report: on gpt-5-mini, 52.9 and 55.6 against 61.3 and 64.7 (Table~\ref{tab:arxiv-d-1}), and 47.5 and 46.3 on gpt-5.4-mini. We did not tune the reproduction down: its settings are those of every other system. The release provides the memory maintenance and retrieval implementation, which we run unchanged, but neither a final-answer prompt, nor the form of the retrieval query, nor a configuration for this benchmark; the adapter supplies these by the rules applied to every system (the full question as the retrieval query, the benchmark's answer prompt and length limits, the release's defaults elsewhere). The provider's content filter does not explain the gap on gpt-5.4-mini: it stopped 39 of 14,520 and 36 of 14,006 construction calls in the two full builds and zeroed no answer. Two other factors can lower its score and are not quantified. The official code consolidates the current topic document when more than 3,600 seconds of wall-clock time have passed, so an interrupted and resumed construction can consolidate where an uninterrupted one would not. Answer parsing is the second: on the first run on deepseek-flash, extracting the final answer tolerantly raised detective reasoning from 31 to 47 of 71 questions for both configurations, a scoring difference and not a change of the system, and every row of this paper uses the tolerant extraction. The published scores and ours therefore stand side by side and are not averaged. Infini Memory is also the only system whose Overall is more than a point lower on gpt-5.4-mini than on gpt-5-mini (by 5.4 and 9.3 points); REMem is level (40.8 against 41.0), and every other reproduced system and SeaMem score higher on gpt-5.4-mini (Tables~\ref{tab:arxiv-2} and~\ref{tab:arxiv-d-3}). We have not isolated the cause. Its memory is written by the backbone itself, so the two runs differ in the stored documents as well as in the reader, and on gpt-5-mini 15 and 33 questions were zeroed by the answer-side filter. On that backbone the evidence of Infini-H exceeded the request limit on 116 questions (109 of event ordering, 6 of recommendation and 1 of summarization) and was cut to at most 200K tokens before the answering call; no answer of Infini-A was produced from cut evidence.

\begin{table}[t]
\centering
\setcounter{table}{0}\caption{\textbf{Scores reported by Ji et al.} (2026, their Table 1; gpt-5-mini) for the systems reproduced here, beside the Overall of our runs (Tables~\ref{tab:arxiv-2} and~\ref{tab:arxiv-d-3}). As reported by the authors; evaluation setup not matched to ours.}\label{tab:arxiv-d-1}
\small\setlength{\tabcolsep}{4pt}
\begin{adjustbox}{max width=\linewidth}
\begin{tabular}{@{}lrrrrrrr@{}}
\toprule
 & \multicolumn{5}{c}{Ji et al., gpt-5-mini} & \multicolumn{2}{c}{Ours, Overall} \\
\cmidrule(lr){2-6}\cmidrule(l){7-8}
System & AR & TTL & LRU & SF & Overall & 5.4-mini & 5-mini \\
\midrule
RAPTOR & 39.4 & 35.4 & 35.5 & 9.0 & 29.8 & 30.9 & 24.1 \\
HippoRAG 2 & 68.7 & 38.8 & 43.2 & 31.5 & 45.5 & 45.4 & 40.2 \\
REMem & 51.9 & 46.6 & 35.5 & 20.5 & 38.6 & 40.8 & 41.0 \\
LightMem & 49.9 & 35.4 & 34.2 & 17.5 & 34.2 & 37.9 & 35.2 \\
Infini-H & 78.0 & 48.4 & 67.8 & 51.0 & 61.3 & 47.5 & 52.9 \\
Infini-A & 81.2 & 51.0 & 68.6 & 58.0 & 64.7 & 46.3 & 55.6 \\
\bottomrule
\end{tabular}
\end{adjustbox}
\end{table}

\phantomsection\label{sec:d-3}\textbf{D.3. Usage.} Token totals in Table~\ref{tab:arxiv-2} count each system's model calls on the result path, judging excluded. For SeaMem on gpt-5.4-mini the three runs use 235.2M, 227.7M and 227.3M tokens. BM25-45k uses about 45.6k tokens per question and long-context reading about 213k. SeaMem's total is about half that of long-context reading and 2.4 times that of BM25-45k.

\phantomsection\label{sec:d-4}\textbf{D.4. Variation between runs.} The full system's standard deviation over three runs is 0.6 on Overall and at most 2.2 on any task (Table~\ref{tab:arxiv-d-2}). For single-run ablations we use the minimal difference detectable between two single runs, estimated from two complete runs of one earlier configuration: about 17 points on detective reasoning, 11 on multi-hop fact consolidation, 7 on long conversational memory and single-hop fact consolidation, 6 on the needle tasks and summarization, 5 on event ordering and 3.4 on MCC. Judging 20 summarization answers a second time moved their mean by 0.77 points while individual answers moved 3.96 points on average (fluency identical on all 20), so summarization differences of one or two points between rows should not be read as meaningful.

\begin{table*}[!t]\centering\small
{\small\textbf{MemoryAgentBench per task, gpt-5.4-mini and gpt-5-mini}}\\[3pt]
\begin{adjustbox}{max width=\textwidth}
\begin{tabular}{llllllllllll}
\toprule
Method & SH-QA & MH-QA & LME & Event & MCC & Rec. & Summ. & DetQA & FC-SH & FC-MH & Overall \\
\midrule
\emph{gpt-5.4-mini} &  &  &  &  &  &  &  &  &  &  &  \\
Long-context & \textbf{90.0}{\scriptsize\,$\pm$\,1.7} & 71.0{\scriptsize\,$\pm$\,1.7} & 66.9{\scriptsize\,$\pm$\,1.7} & 79.4{\scriptsize\,$\pm$\,1.6} & \underline{89.8}{\scriptsize\,$\pm$\,1.2} & 14.9{\scriptsize\,$\pm$\,2.2} & \textbf{41.4}{\scriptsize\,$\pm$\,1.3} & \textbf{77.9}{\scriptsize\,$\pm$\,1.6} & 75.0{\scriptsize\,$\pm$\,1.7} & 21.0{\scriptsize\,$\pm$\,1.0} & \underline{59.2}{\scriptsize\,$\pm$\,0.8} \\
BM25-45k & 78.3{\scriptsize\,$\pm$\,1.2} & 71.3{\scriptsize\,$\pm$\,2.1} & 65.9{\scriptsize\,$\pm$\,0.2} & \underline{81.9}{\scriptsize\,$\pm$\,0.3} & 89.1{\scriptsize\,$\pm$\,0.8} & 16.2{\scriptsize\,$\pm$\,0.9} & 34.9{\scriptsize\,$\pm$\,1.0} & \underline{73.2}{\scriptsize\,$\pm$\,2.4} & \underline{77.7}{\scriptsize\,$\pm$\,1.5} & 17.7{\scriptsize\,$\pm$\,1.2} & 57.2{\scriptsize\,$\pm$\,0.5} \\
RAPTOR & 52.0{\scriptsize\,$\pm$\,2.0} & 56.3{\scriptsize\,$\pm$\,3.1} & 39.1{\scriptsize\,$\pm$\,0.2} & 64.3{\scriptsize\,$\pm$\,2.2} & 23.7{\scriptsize\,$\pm$\,3.1} & 13.3{\scriptsize\,$\pm$\,0.7} & 24.5{\scriptsize\,$\pm$\,0.5} & 54.5{\scriptsize\,$\pm$\,2.2} & 23.3{\scriptsize\,$\pm$\,0.6} & 1.7{\scriptsize\,$\pm$\,1.2} & 30.9{\scriptsize\,$\pm$\,0.1} \\
HippoRAG 2 & 68.3{\scriptsize\,$\pm$\,5.7} & 68.3{\scriptsize\,$\pm$\,1.2} & 56.3{\scriptsize\,$\pm$\,0.3} & 55.7{\scriptsize\,$\pm$\,3.2} & 87.6{\scriptsize\,$\pm$\,0.3} & \underline{16.3}{\scriptsize\,$\pm$\,0.7} & 18.6{\scriptsize\,$\pm$\,8.8} & 66.7{\scriptsize\,$\pm$\,4.9} & 46.3{\scriptsize\,$\pm$\,5.1} & 3.7{\scriptsize\,$\pm$\,1.2} & 45.4{\scriptsize\,$\pm$\,2.7} \\
REMem & 85.3{\scriptsize\,$\pm$\,0.6} & \underline{76.7}{\scriptsize\,$\pm$\,2.1} & 62.9{\scriptsize\,$\pm$\,3.5} & 79.9{\scriptsize\,$\pm$\,1.4} & 57.2{\scriptsize\,$\pm$\,12.4} & 6.7{\scriptsize\,$\pm$\,1.3} & 0.6{\scriptsize\,$\pm$\,0.6} & 52.1{\scriptsize\,$\pm$\,6.5} & 52.0{\scriptsize\,$\pm$\,7.9} & 5.3{\scriptsize\,$\pm$\,0.6} & 40.8{\scriptsize\,$\pm$\,1.9} \\
LightMem & 48.7{\scriptsize\,$\pm$\,12.1} & 62.7{\scriptsize\,$\pm$\,1.5} & 52.8{\scriptsize\,$\pm$\,0.8} & 68.8{\scriptsize\,$\pm$\,3.3} & 73.9{\scriptsize\,$\pm$\,3.6} & 12.7{\scriptsize\,$\pm$\,1.5} & 7.7{\scriptsize\,$\pm$\,11.0} & 35.2{\scriptsize\,$\pm$\,7.5} & 50.7{\scriptsize\,$\pm$\,7.6} & 6.3{\scriptsize\,$\pm$\,2.1} & 37.9{\scriptsize\,$\pm$\,1.1} \\
A-MEM & 54.0{\scriptsize\,$\pm$\,2.6} & 58.3{\scriptsize\,$\pm$\,3.1} & 32.8{\scriptsize\,$\pm$\,0.8} & 77.9{\scriptsize\,$\pm$\,0.8} & 89.6{\scriptsize\,$\pm$\,0.9} & 13.3{\scriptsize\,$\pm$\,0.9} & \underline{38.7}{\scriptsize\,$\pm$\,0.7} & 67.1{\scriptsize\,$\pm$\,1.6} & 32.0{\scriptsize\,$\pm$\,2.0} & 6.7{\scriptsize\,$\pm$\,1.5} & 44.9{\scriptsize\,$\pm$\,0.1} \\
Infini-H & 31.3{\scriptsize\,$\pm$\,3.5} & 53.7{\scriptsize\,$\pm$\,0.6} & \underline{68.0}{\scriptsize\,$\pm$\,0.9} & 74.2{\scriptsize\,$\pm$\,1.8} & 87.9{\scriptsize\,$\pm$\,0.3} & 15.6{\scriptsize\,$\pm$\,1.0} & 20.3{\scriptsize\,$\pm$\,1.4} & 42.3{\scriptsize\,$\pm$\,3.7} & 70.3{\scriptsize\,$\pm$\,7.6} & \underline{30.0}{\scriptsize\,$\pm$\,5.3} & 47.5{\scriptsize\,$\pm$\,2.2} \\
Infini-A & 33.7{\scriptsize\,$\pm$\,2.3} & 55.0{\scriptsize\,$\pm$\,1.0} & 66.9{\scriptsize\,$\pm$\,2.5} & 73.9{\scriptsize\,$\pm$\,0.9} & 85.9{\scriptsize\,$\pm$\,0.8} & 13.4{\scriptsize\,$\pm$\,1.2} & 22.0{\scriptsize\,$\pm$\,1.0} & 42.3{\scriptsize\,$\pm$\,4.2} & 67.7{\scriptsize\,$\pm$\,6.4} & 24.7{\scriptsize\,$\pm$\,4.6} & 46.3{\scriptsize\,$\pm$\,2.0} \\
\textbf{SeaMem (ours)} & \underline{88.3}{\scriptsize\,$\pm$\,2.1} & \textbf{78.3}{\scriptsize\,$\pm$\,0.6} & \textbf{70.0}{\scriptsize\,$\pm$\,1.9} & \textbf{87.4}{\scriptsize\,$\pm$\,0.5} & \textbf{90.3}{\scriptsize\,$\pm$\,0.5} & \textbf{19.3}{\scriptsize\,$\pm$\,2.2} & \underline{38.7}{\scriptsize\,$\pm$\,0.9} & 68.1{\scriptsize\,$\pm$\,1.6} & \textbf{95.3}{\scriptsize\,$\pm$\,0.6} & \textbf{32.7}{\scriptsize\,$\pm$\,1.2} & \textbf{63.3}{\scriptsize\,$\pm$\,0.6} \\
\emph{gpt-5-mini} &  &  &  &  &  &  &  &  &  &  &  \\
RAPTOR & 41.0 & 41.0 & 37.3 & 60.0 & 12.8 & 13.2 & 15.5 & 50.7 & 9.0 & 2.0 & 24.1 \\
HippoRAG 2 & 59.0 & 63.0 & 52.3 & 66.8 & 81.2 & 13.9 & 19.4 & 57.7 & 27.0 & 2.0 & 40.2 \\
REMem & 82.0 & \textbf{82.0} & 56.0 & 68.0 & 76.2 & 0.0 & 5.4 & 35.2 & 64.0 & 3.0 & 41.0 \\
LightMem & 70.0 & 72.0 & 26.3 & 63.2 & 82.0 & 15.6 & 7.1 & 32.4 & 26.0 & 3.0 & 35.2 \\
A-MEM & 56.0 & 56.0 & 32.0 & 69.2 & 83.4 & 12.7 & \textbf{29.2} & \textbf{62.0} & 28.0 & 3.0 & 40.6 \\
Infini-H & 82.0 & 65.0 & 72.3 & \underline{77.0} & 84.4 & \underline{16.3} & \underline{28.1} & \underline{60.6} & 62.0 & 24.0 & 52.9 \\
Infini-A & \underline{87.0} & 65.0 & \underline{73.0} & 75.8 & \underline{85.6} & \textbf{16.7} & 23.4 & 59.2 & \underline{72.0} & \underline{38.0} & \underline{55.6} \\
\textbf{SeaMem (ours)} & \textbf{92.0} & \underline{80.0} & \textbf{75.7} & \textbf{82.6} & \textbf{87.6} & 15.3 & 25.7 & 59.2 & \textbf{94.0} & \textbf{39.0} & \textbf{60.7} \\
\bottomrule
\end{tabular}
\end{adjustbox}
\setcounter{table}{1}\caption{\textbf{MemoryAgentBench per task.} Same conventions as Table 2. REMem's summarization is near zero on gpt-5-mini as well (5.4). The plain reads were run on gpt-5.4-mini only. Best in bold, second best underlined.}\label{tab:arxiv-d-2}
\end{table*}

\begin{table}[t]
\centering
\setcounter{table}{2}\caption{\textbf{MemoryAgentBench on gpt-5-mini:} capability scores (0 to 100), evidence-type means, and total tokens in millions. Same conventions as Table~\ref{tab:arxiv-2}; one run per system. Best in bold, second best underlined. $^\dagger$ Reproduction 8.4 and 9.1 points below the Overall its authors report on this backbone (Table~\ref{tab:arxiv-d-1}; Appendix~\hyperref[sec:d-2]{D.2}).}\label{tab:arxiv-d-3}
\small\setlength{\tabcolsep}{4pt}
{\small\textbf{MemoryAgentBench, gpt-5-mini}}\\[3pt]
{\small (a) Benchmark capabilities}\\[2pt]
\begin{adjustbox}{max width=\linewidth}
\begin{tabular}{lccccc}
\toprule
Method & AR & TTL & LRU & SF & Overall \\
\midrule
\multicolumn{6}{@{}l}{\emph{Structure-augmented RAG agents}} \\
RAPTOR & 44.8 & 13.0 & 33.1 & 5.5 & 24.1 \\
HippoRAG 2 & 60.3 & 47.6 & 38.6 & 14.5 & 40.2 \\
\midrule
\multicolumn{6}{@{}l}{\emph{Agentic memory agents}} \\
REMem & 72.0 & 38.1 & 20.3 & 33.5 & 41.0 \\
LightMem & 57.9 & 48.8 & 19.7 & 14.5 & 35.2 \\
A-MEM & 53.3 & 48.0 & \textbf{45.6} & 15.5 & 40.6 \\
Infini-H & 74.1 & 50.4 & \underline{44.3} & 43.0 & 52.9$^\dagger$ \\
Infini-A & \underline{75.2} & \underline{51.1} & 41.3 & \underline{55.0} & \underline{55.6}$^\dagger$ \\
\textbf{SeaMem (ours)} & \textbf{82.6} & \textbf{51.5} & 42.4 & \textbf{66.5} & \textbf{60.7} \\
\bottomrule
\end{tabular}
\end{adjustbox}

\vspace{4pt}
{\small (b) Evidence types and total tokens (M)}\\[2pt]
\begin{adjustbox}{max width=\linewidth}
\begin{tabular}{lccccc}
\toprule
Method & Lookup & Chained & Coverage & Overall & Tokens \\
\midrule
\multicolumn{6}{@{}l}{\emph{Structure-augmented RAG agents}} \\
RAPTOR & 36.7 & 21.5 & 23.0 & 24.1 & \textbf{81.4} \\
HippoRAG 2 & 50.9 & 32.5 & 43.1 & 40.2 & 197.1 \\
\midrule
\multicolumn{6}{@{}l}{\emph{Agentic memory agents}} \\
REMem & 71.3 & 42.5 & 29.2 & 41.0 & \underline{179.5} \\
LightMem & 53.1 & 37.5 & 34.3 & 35.2 & 183.7 \\
A-MEM & 51.1 & 29.5 & 46.8 & 40.6 & 327.6 \\
Infini-H & 73.7 & 44.5 & \textbf{47.3} & 52.9$^\dagger$ & 594.7 \\
Infini-A & \underline{78.3} & \underline{51.5} & 46.2 & \underline{55.6}$^\dagger$ & 524.0 \\
\textbf{SeaMem (ours)} & \textbf{89.5} & \textbf{59.5} & \underline{46.9} & \textbf{60.7} & 224.1 \\
\bottomrule
\end{tabular}
\end{adjustbox}
\end{table}

\begin{table}[t]
\centering
\setcounter{table}{3}\caption{\textbf{MemoryAgentBench on deepseek-flash:} capability scores (0 to 100), evidence-type means, and total tokens in millions. Same conventions as Table~\ref{tab:arxiv-2}; one run per system. Best in bold, second best underlined.}\label{tab:arxiv-d-4}
\small\setlength{\tabcolsep}{4pt}
{\small\textbf{MemoryAgentBench, deepseek-flash}}\\[3pt]
{\small (a) Benchmark capabilities}\\[2pt]
\begin{adjustbox}{max width=\linewidth}
\begin{tabular}{lccccc}
\toprule
Method & AR & TTL & LRU & SF & Overall \\
\midrule
\multicolumn{6}{@{}l}{\emph{Structure-augmented RAG agents}} \\
RAPTOR & 33.0 & 17.2 & 27.8 & 7.0 & 21.2 \\
HippoRAG 2 & 57.7 & 46.4 & 50.6 & \underline{36.0} & \underline{47.7} \\
\midrule
\multicolumn{6}{@{}l}{\emph{Agentic memory agents}} \\
REMem & \underline{72.0} & 17.4 & 23.3 & 23.0 & 33.9 \\
LightMem & 47.9 & 37.6 & 23.7 & 21.0 & 32.6 \\
A-MEM & 49.2 & \underline{50.4} & \underline{53.8} & 16.0 & 42.3 \\
Infini-H & 53.6 & 42.6 & 52.9 & 6.0 & 38.8 \\
Infini-A & 52.7 & 41.9 & 50.7 & 8.0 & 38.3 \\
\textbf{SeaMem (ours)} & \textbf{74.6} & \textbf{52.6} & \textbf{58.0} & \textbf{42.0} & \textbf{56.8} \\
\bottomrule
\end{tabular}
\end{adjustbox}

\vspace{4pt}
{\small (b) Evidence types and total tokens (M)}\\[2pt]
\begin{adjustbox}{max width=\linewidth}
\begin{tabular}{lccccc}
\toprule
Method & Lookup & Chained & Coverage & Overall & Tokens \\
\midrule
\multicolumn{6}{@{}l}{\emph{Structure-augmented RAG agents}} \\
RAPTOR & 34.9 & 12.5 & 22.5 & 21.2 & \textbf{73.1} \\
HippoRAG 2 & 63.3 & 31.5 & 48.5 & \underline{47.7} & 118.9 \\
\midrule
\multicolumn{6}{@{}l}{\emph{Agentic memory agents}} \\
REMem & \underline{65.8} & \underline{37.0} & 20.3 & 33.9 & 140.7 \\
LightMem & 43.1 & 27.5 & 30.7 & 32.6 & \underline{85.2} \\
A-MEM & 51.3 & 23.5 & \underline{52.1} & 42.3 & 291.1 \\
Infini-H & 45.9 & 26.5 & 47.8 & 38.8 & 256.2 \\
Infini-A & 44.2 & 28.0 & 46.3 & 38.3 & 386.7 \\
\textbf{SeaMem (ours)} & \textbf{82.7} & \textbf{39.0} & \textbf{55.3} & \textbf{56.8} & 325.9 \\
\bottomrule
\end{tabular}
\end{adjustbox}
\end{table}

\begin{table*}[!t]
\centering
\setcounter{table}{4}\caption{\textbf{Ablations per task (gpt-5.4-mini).} Task scores (0 to 100) of every configuration, one run each; SeaMem is the one of its three runs whose Overall is closest to their mean. Task abbreviations as in Table~\ref{tab:arxiv-1}; LME is long conversational memory.}\label{tab:arxiv-d-5}
\small\setlength{\tabcolsep}{4pt}
{\small\textbf{Ablations per task, MemoryAgentBench, gpt-5.4-mini}}\\[3pt]
\begin{adjustbox}{max width=\textwidth}
\begin{tabular}{lrrrrrrrrrr}
\toprule
Configuration & SH-QA & MH-QA & LME & Event & MCC & Rec. & Summ. & DetQA & FC-SH & FC-MH \\
\midrule
\textbf{SeaMem} & 90.0 & \underline{78.0} & \underline{71.7} & \underline{87.6} & \underline{90.0} & 16.8 & 37.7 & \underline{69.0} & \underline{95.0} & 32.0 \\
w/o source-derived structure & 90.0 & 77.0 & 64.3 & 83.4 & 84.4 & 16.8 & 28.0 & 63.4 & 94.0 & \textbf{40.0} \\
w/o Owners & 88.0 & 75.0 & 66.7 & 86.6 & 89.0 & 15.7 & 28.3 & \textbf{71.8} & \textbf{96.0} & 11.0 \\
w/o Planner & \underline{91.0} & \textbf{79.0} & 65.0 & 86.2 & 89.6 & \underline{17.7} & \textbf{41.3} & \textbf{71.8} & \underline{95.0} & 9.0 \\
w/o Families & 88.0 & 76.0 & \textbf{72.7} & 86.2 & \textbf{91.0} & \textbf{19.9} & \underline{39.3} & 67.6 & \textbf{96.0} & \underline{33.0} \\
w/o Owners and Families & \textbf{92.0} & 75.0 & 66.7 & \textbf{88.0} & 88.8 & 16.8 & 32.2 & 67.6 & \underline{95.0} & 13.0 \\
\bottomrule
\end{tabular}
\end{adjustbox}
\end{table*}

\begin{table*}[!t]
\centering
\setcounter{table}{5}\caption{\textbf{Full system minus each single-run ablation, per question (points; 95\% paired bootstrap interval over questions).} The full system is the mean of its three runs; summarization uses the answers within the 1,200-token cap. An asterisk marks an interval that excludes zero.}\label{tab:arxiv-d-6}
\small\setlength{\tabcolsep}{4pt}
{\small\textbf{Paired differences of the ablations, MemoryAgentBench, gpt-5.4-mini}}\\[3pt]
\begin{adjustbox}{max width=\textwidth}
\begin{tabular}{lllll}
\toprule
Task & w/o source-derived structure & w/o Owners & w/o Planner & w/o Families \\
\midrule
SH-QA & \ensuremath{-}1.7 [\ensuremath{-}5.7, +2.3] & +0.3 [\ensuremath{-}5.7, +6.7] & \ensuremath{-}2.7 [\ensuremath{-}8.7, +3.3] & +0.3 [\ensuremath{-}2.0, +2.7] \\
Event & +4.0 [+1.0, +7.2]* & +0.8 [\ensuremath{-}2.4, +3.9] & +1.2 [\ensuremath{-}1.8, +4.2] & +1.2 [\ensuremath{-}1.3, +3.7] \\
FC-SH & +1.3 [0.0, +3.7] & \ensuremath{-}0.7 [\ensuremath{-}3.0, +1.0] & +0.3 [\ensuremath{-}3.3, +4.0] & \ensuremath{-}0.7 [\ensuremath{-}2.0, 0.0] \\
MH-QA & +1.3 [\ensuremath{-}2.3, +5.3] & +3.3 [\ensuremath{-}0.7, +8.0] & \ensuremath{-}0.7 [\ensuremath{-}5.0, +3.7] & +2.3 [0.0, +5.3] \\
FC-MH & \ensuremath{-}7.3 [\ensuremath{-}14.7, +0.3] & +21.7 [+12.7, +31.0]* & +23.7 [+14.7, +32.7]* & \ensuremath{-}0.3 [\ensuremath{-}5.3, +4.7] \\
MCC & +5.9 [+3.1, +8.7]* & +1.3 [\ensuremath{-}0.7, +3.3] & +0.7 [\ensuremath{-}0.9, +2.2] & \ensuremath{-}0.7 [\ensuremath{-}1.7, +0.3] \\
Rec. & +2.4 [\ensuremath{-}1.5, +6.3] & +3.6 [+0.1, +7.1]* & +1.6 [\ensuremath{-}2.3, +5.6] & \ensuremath{-}0.6 [\ensuremath{-}4.3, +2.9] \\
Summ. & +10.7 [+7.2, +14.3]* & +10.4 [+7.2, +13.5]* & \ensuremath{-}2.6 [\ensuremath{-}4.8, \ensuremath{-}0.4]* & \ensuremath{-}0.6 [\ensuremath{-}3.3, +2.1] \\
DetQA & +4.7 [\ensuremath{-}4.2, +14.1] & \ensuremath{-}3.8 [\ensuremath{-}12.2, +4.7] & \ensuremath{-}3.8 [\ensuremath{-}11.3, +3.8] & +0.5 [\ensuremath{-}6.6, +8.0] \\
LME & +5.7 [+1.7, +9.7]* & +3.3 [\ensuremath{-}0.3, +7.1] & +5.0 [+0.6, +9.6]* & \ensuremath{-}2.7 [\ensuremath{-}5.9, +0.6] \\
\bottomrule
\end{tabular}
\end{adjustbox}
\end{table*}

\begin{table}[t]
\centering
\setcounter{table}{6}\caption{\textbf{Ablations: the two configurations not shown in Table~\ref{tab:arxiv-4} (gpt-5.4-mini).} Same conventions as Table 4. \emph{w/o Families} removes the Family links only; \emph{w/o Owners and Families} removes both. Every row is one run; SeaMem is the one of its three runs whose Overall is closest to their mean.}\label{tab:arxiv-d-7}
\small\setlength{\tabcolsep}{4pt}
{\small\textbf{All ablation configurations, MemoryAgentBench, gpt-5.4-mini}}\\[3pt]
{\small (a) Benchmark capabilities}\\[2pt]
\begin{adjustbox}{max width=\linewidth}
\begin{tabular}{lccccc}
\toprule
Configuration & AR & TTL & LRU & SF & Overall \\
\midrule
\textbf{SeaMem} & \textbf{81.8} & \underline{53.4} & \textbf{53.4} & \underline{63.5} & \underline{63.0} \\
w/o Families & \underline{80.7} & \textbf{55.5} & \textbf{53.4} & \textbf{64.5} & \textbf{63.5} \\
w/o Owners and Families & 80.4 & 52.8 & \underline{49.9} & 54.0 & 59.3 \\
\bottomrule
\end{tabular}
\end{adjustbox}

\vspace{4pt}
{\small (b) Evidence types}\\[2pt]
\begin{adjustbox}{max width=\linewidth}
\begin{tabular}{lcccc}
\toprule
Configuration & Lookup & Chained & Coverage & Overall \\
\midrule
\textbf{SeaMem} & \underline{90.9} & \textbf{55.0} & \underline{53.4} & \underline{63.0} \\
w/o Families & 90.1 & \underline{54.5} & \textbf{54.5} & \textbf{63.5} \\
w/o Owners and Families & \textbf{91.7} & 44.0 & 51.4 & 59.3 \\
\bottomrule
\end{tabular}
\end{adjustbox}
\end{table}

\phantomsection\label{sec:d-5}\textbf{D.5. Whether the Planner notices a missing record.} On two tasks the answer can be checked against the Reader's evidence, and the Planner ends a query either by declaring its evidence sufficient or by searching to its limit of twelve rounds (Table~\ref{tab:arxiv-d-8}). On multi-hop fact consolidation, where a cue exists, the ending follows delivery: the Planner declared sufficiency on 94\% of the questions whose answer had been delivered and on 48\% of those where it had not. On classification the declaration carries no such signal: the Planner declared sufficiency on all 19 questions whose evidence held no example of the correct label, as on every other, after 1.6 calls, and was right on 5\% of them against 93\% otherwise. A classification question may invite an immediate answer whatever was read; what the comparison establishes is that the declaration cannot signal missing evidence there. A missing record that the evidence in hand points to is pursued; one that nothing points to is not. The plain reads do deliver such an example on every question, by reading 42K and 106K tokens where SeaMem's Reader receives 472: the gap is the cost of reading a small part of the history.

\begin{table*}[t]
\centering
\setcounter{table}{7}\caption{\textbf{Does the Planner's declaration of sufficiency follow delivery? Questions on which the Planner ended by declaring its evidence sufficient, among those whose reference answer was and was not in the Reader's evidence (for MCC, a stored example carrying the correct label).} gpt-5.4-mini. Every question without a declared sufficiency ended at the limit of twelve planning rounds. Every row is one run; SeaMem is the run of Table 4. p is Fisher's exact test, two-sided.}\label{tab:arxiv-d-8}
\small\setlength{\tabcolsep}{9pt}
{\small\textbf{MemoryAgentBench, gpt-5.4-mini: the Planner's declaration of sufficiency}}\\[3pt]
\begin{adjustbox}{max width=\textwidth}
\begin{tabular}{@{}lllr@{}}
\toprule
Configuration & Answer delivered & Answer not delivered & p \\
\midrule
\multicolumn{4}{@{}l}{\emph{FC-MH (chained)}} \\
\quad SeaMem & 47 / 50 (94\%) & 24 / 50 (48\%) & $<$ 0.001 \\
\quad w/o source-derived structure & 54 / 59 (92\%) & 15 / 41 (37\%) & $<$ 0.001 \\
\midrule
\multicolumn{4}{@{}l}{\emph{MCC (coverage)}} \\
\quad SeaMem & 481 / 481 (100\%) & 19 / 19 (100\%) & 1.00 \\
\quad w/o source-derived structure & 435 / 459 (95\%) & 38 / 41 (93\%) & 0.48 \\
\bottomrule
\end{tabular}
\end{adjustbox}
\end{table*}

\begin{table*}[!t]\centering\small\setlength{\tabcolsep}{3.5pt}
{\small\textbf{BEAM per ability, gpt-5-mini}}\\[3pt]
\begin{adjustbox}{max width=\textwidth}
\begin{tabular}{@{}l rrrrr rrrrr rrrrr@{}}
\toprule
 & \multicolumn{5}{c}{100K} & \multicolumn{5}{c}{500K} & \multicolumn{5}{c}{1M} \\
\cmidrule(lr){2-6}\cmidrule(lr){7-11}\cmidrule(l){12-16}
Ability & LC & RAG & LIGHT & Sea. & w/o P. & LC & RAG & LIGHT & Sea. & w/o P. & LC & RAG & LIGHT & Sea. & w/o P. \\
\midrule
Abstention & \underline{0.45} & \textbf{0.55} & 0.40 & 0.40 & 0.40 & \underline{0.56} & \textbf{0.57} & 0.53 & 0.39 & 0.35 & \textbf{0.64} & 0.48 & \underline{0.52} & 0.43 & 0.33 \\
Contradiction Resolution & 0.09 & \underline{0.13} & 0.09 & \textbf{0.54} & 0.54 & \underline{0.11} & 0.10 & 0.09 & \textbf{0.55} & 0.50 & 0.13 & \underline{0.19} & 0.13 & \textbf{0.45} & 0.57 \\
Event Ordering & \underline{0.32} & 0.22 & 0.22 & \textbf{0.46} & 0.52 & 0.26 & 0.25 & \underline{0.27} & \textbf{0.51} & 0.55 & 0.27 & \underline{0.28} & \underline{0.28} & \textbf{0.56} & 0.61 \\
Information Extraction & \textbf{0.77} & 0.65 & 0.71 & \underline{0.72} & 0.79 & 0.18 & 0.57 & \underline{0.58} & \textbf{0.59} & 0.60 & 0.33 & \textbf{0.67} & 0.54 & \underline{0.64} & 0.66 \\
Instruction Following & \textbf{0.69} & 0.57 & \underline{0.68} & 0.51 & 0.58 & 0.44 & 0.46 & \textbf{0.57} & \underline{0.55} & 0.52 & 0.62 & \underline{0.67} & \textbf{0.74} & 0.62 & 0.65 \\
Knowledge Update & \textbf{0.53} & 0.25 & 0.44 & \underline{0.50} & 0.55 & 0.23 & \underline{0.44} & 0.42 & \textbf{0.49} & 0.51 & 0.04 & \textbf{0.49} & \underline{0.43} & \underline{0.43} & 0.50 \\
Multi-Hop Reasoning & \underline{0.50} & 0.47 & 0.46 & \textbf{0.54} & 0.56 & 0.23 & \underline{0.38} & 0.29 & \textbf{0.49} & 0.51 & 0.31 & \underline{0.45} & 0.41 & \textbf{0.50} & 0.54 \\
Preference Following & 0.74 & 0.79 & \underline{0.83} & \textbf{0.91} & 0.88 & 0.78 & 0.80 & \underline{0.84} & \textbf{0.87} & 0.89 & 0.74 & \underline{0.78} & \textbf{0.83} & \underline{0.78} & 0.82 \\
Summarization & \textbf{0.69} & 0.42 & \underline{0.62} & 0.37 & 0.54 & \underline{0.62} & 0.61 & \textbf{0.68} & 0.50 & 0.64 & \underline{0.63} & 0.57 & \textbf{0.73} & 0.45 & 0.61 \\
Temporal Reasoning & \underline{0.39} & 0.36 & 0.30 & \textbf{0.44} & 0.41 & 0.11 & \underline{0.33} & 0.30 & \textbf{0.42} & 0.43 & 0.05 & \underline{0.20} & 0.19 & \textbf{0.28} & 0.29 \\
\midrule
Average & \underline{0.52} & 0.44 & 0.47 & \textbf{0.54} & 0.58 & 0.35 & 0.45 & \underline{0.46} & \textbf{0.54} & 0.55 & 0.38 & \underline{0.48} & \underline{0.48} & \textbf{0.52} & 0.56 \\
\bottomrule
\end{tabular}
\end{adjustbox}
\setcounter{table}{8}\caption{\textbf{BEAM per ability (gpt-5-mini).} Scores (0 to 1) on each of the ten abilities at three history lengths, one run per system; Average is the mean over abilities, as in Table 3. Long-context, RAG and LIGHT are the benchmark's implementations. Among the four systems of Table~\ref{tab:arxiv-3}, the best in each row is in bold and the second best underlined; the last column of each block is the ablation without the Planner. LC: long-context; Sea.: SeaMem; w/o P.: SeaMem without the Planner.}\label{tab:arxiv-d-9}
\end{table*}

\begin{table}[t]
\centering
\setcounter{table}{9}\caption{\textbf{BEAM:} SeaMem minus each baseline, paired by conversation (average over the ten abilities; 95\% bootstrap interval over conversations). 20, 35 and 35 conversations; one run per system. An asterisk marks an interval that excludes zero.}\label{tab:arxiv-d-10}
\small\setlength{\tabcolsep}{4pt}
{\small\textbf{BEAM, gpt-5-mini: paired margins}}\\[3pt]
\begin{adjustbox}{max width=\linewidth}
\begin{tabular}{@{}lll@{}}
\toprule
Length & Baseline & SeaMem minus baseline \\
\midrule
100K & Long-context & +0.021 [\ensuremath{-}0.025, +0.069] \\
 & RAG & +0.097 [+0.055, +0.146]* \\
 & LIGHT & +0.065 [+0.022, +0.108]* \\
\midrule
500K & Long-context & +0.184 [+0.151, +0.216]* \\
 & RAG & +0.085 [+0.053, +0.119]* \\
 & LIGHT & +0.079 [+0.046, +0.111]* \\
\midrule
1M & Long-context & +0.139 [+0.112, +0.165]* \\
 & RAG & +0.039 [+0.012, +0.066]* \\
 & LIGHT & +0.035 [+0.004, +0.067]* \\
\bottomrule
\end{tabular}
\end{adjustbox}
\end{table}

\phantomsection\label{sec:d-6}\textbf{D.6. Whether the answer reached the answering call.} For the tasks whose reference answer is a short string we check whether it occurs in the evidence given to the answering call: the Reader's evidence for SeaMem, the retrieved chunks for BM25-45k, and the retained context for long-context reading. Answers and evidence are normalized with the benchmark's own normalizer. For MCC a question counts as delivered if the evidence contains a stored example carrying the reference label. We use the measure only where a correct answer almost never occurs without it: single-hop needle QA, the two fact consolidation tasks and MCC (Table~\ref{tab:arxiv-d-11}, fifth column). On event ordering, detective reasoning and long conversational memory the reference is an option or a paraphrase, and on multi-hop needle QA many references are yes or no; these tasks are left out, as are summarization and recommendation, which have no reference string. For long evidence the occurrence of a string is an upper bound on delivery, so the delivery of the plain reads is overstated and their accuracy when delivered understated; for SeaMem's evidence of tens to a few thousand tokens the measure is tight. Every row is one run; SeaMem is the run of Table 4. In its three runs the Planner had declared its evidence sufficient on 21 of 56, 20 of 53, 24 of 50 undelivered multi-hop consolidation questions and on 16 of 16, 20 of 20, 19 of 19 undelivered classification questions (Table~\ref{tab:arxiv-d-8}). The lookup tasks have too few undelivered questions to compare (2 and 1 of 100). Rows for the reproduced systems are not included; A-MEM and LightMem did not save their final evidence.

\begin{table*}[!t]\centering\small
{\small\textbf{MemoryAgentBench, gpt-5.4-mini: answer delivery, all configurations}}\\[3pt]
\begin{adjustbox}{max width=\textwidth}
\begin{tabular}{llrrllr}
\toprule
Task & Configuration & \shortstack[r]{Delivered\\(\%)} & \shortstack[r]{Right if\\delivered (\%)} & \shortstack[l]{Right if not\\delivered (\%)} & \shortstack[l]{Wrong answers:\\not delivered / all} & \shortstack[r]{Evidence\\tokens} \\
\midrule
SH-QA & SeaMem & \underline{98.0} & 91.8 & 0.0 & 2 / 10 & 2,202 \\
SH-QA & w/o source-derived structure & 97.0 & \underline{92.8} & 0.0 & 3 / 10 & \underline{1,961} \\
SH-QA & w/o Planner & \textbf{100.0} & 91.0 & n.a. & 0 / 9 & 28,728 \\
SH-QA & Top-10 records & 95.0 & 89.5 & 0.0 & 5 / 15 & \textbf{1,697} \\
SH-QA & BM25-45k & 80.0 & \textbf{93.8} & 20.0 & 16 / 21 & 40,767 \\
SH-QA & Long-context & \textbf{100.0} & 92.0 & n.a. & 0 / 8 & 204,548 \\
FC-SH & SeaMem & \underline{99.0} & \textbf{96.0} & 0.0 & 1 / 5 & \textbf{58} \\
FC-SH & w/o source-derived structure & \underline{99.0} & \underline{94.9} & 0.0 & 1 / 6 & \underline{60} \\
FC-SH & w/o Planner & \underline{99.0} & \textbf{96.0} & 0.0 & 1 / 5 & 143 \\
FC-SH & Top-10 records & \underline{99.0} & \textbf{96.0} & 0.0 & 1 / 5 & 143 \\
FC-SH & BM25-45k & 96.0 & 79.2 & 0.0 & 4 / 24 & 42,788 \\
FC-SH & Long-context & \textbf{100.0} & 76.0 & n.a. & 0 / 24 & 262,000 \\
FC-MH & SeaMem & 50.0 & \underline{64.0} & 0.0 & 50 / 68 & \underline{189} \\
FC-MH & w/o source-derived structure & \underline{59.0} & \textbf{67.8} & 0.0 & 41 / 60 & 202 \\
FC-MH & w/o Planner & 11.0 & 45.5 & 4.5 & 85 / 91 & \textbf{147} \\
FC-MH & Top-10 records & 11.0 & 45.5 & 4.5 & 85 / 91 & \textbf{147} \\
FC-MH & BM25-45k & 58.0 & 25.9 & 9.5 & 38 / 81 & 42,812 \\
FC-MH & Long-context & \textbf{97.0} & 20.6 & 0.0 & 3 / 80 & 262,000 \\
MCC & SeaMem & \underline{96.2} & \underline{93.3} & 5.3 & 18 / 50 & \underline{472} \\
MCC & w/o source-derived structure & 91.8 & 91.9 & 0.0 & 41 / 78 & \textbf{276} \\
MCC & w/o Planner & 95.4 & \textbf{93.9} & 0.0 & 23 / 52 & 2,701 \\
MCC & BM25-45k & \textbf{100.0} & 89.4 & n.a. & 0 / 53 & 42,150 \\
MCC & Long-context & \textbf{100.0} & 91.2 & n.a. & 0 / 44 & 106,448 \\
\bottomrule
\end{tabular}
\end{adjustbox}
\setcounter{table}{10}\caption{\textbf{Reference answer in the evidence of the answering call (gpt-5.4-mini).} Delivered: share of questions whose evidence contains the reference answer. Evidence tokens: mean over questions, excluding the question and instructions. Every row is one run; SeaMem is the run of Table 4. \emph{Top-10 records} is the control of Table~\ref{tab:arxiv-6}; on the single-hop and multi-hop needle tasks it answers 85 and 73 of 100 questions with ten records, and 90 and 77 with as many records as the structured read delivers.}\label{tab:arxiv-d-11}
\end{table*}

\section{Comparison with Related Mechanisms}\label{sec:e}

\begin{table*}[t]
\centering
\setcounter{table}{0}\caption{\textbf{Mechanisms of the closest systems and their relation to SeaMem.} How each system builds its memory and reads it, and what SeaMem shares with it or does differently.}\label{tab:arxiv-e-1}
\small\setlength{\tabcolsep}{4pt}
\begin{tabular}{@{}>{\raggedright\arraybackslash}p{0.14\textwidth}>{\raggedright\arraybackslash}p{0.27\textwidth}>{\raggedright\arraybackslash}p{0.27\textwidth}>{\raggedright\arraybackslash}p{0.25\textwidth}@{}}
\toprule
System & Memory construction & Access & Relation to SeaMem \\
\midrule
HippoRAG 2 & entity and passage graph extracted by a model & Personalized PageRank with one model filtering step & fixed pipeline over an extracted store \\[3pt]
LightMem & filtering, compression, topic organization, offline consolidation & similarity retrieval over the compressed store & rewriting route \\[3pt]
REMem & temporal gists and facts in a hybrid graph & model-chosen tools, iterative & model-driven access over a rewritten store \\[3pt]
Infini Memory & topic documents maintained by buffered writing and consolidation & hybrid retrieval, or successive model-chosen searches & closest: organized memory with model-chosen reads; reads derived documents \\[3pt]
RAPTOR & recursive summary tree & tree traversal or collapsed ranking & derived text is the content read \\[3pt]
A-MEM & notes with attributes and evolving links & similarity retrieval over notes & extraction route with model-written links \\[3pt]
EdgeMem, TierMem, ECHO & source-preserving indexes; provenance tiers; closure packing & ranked source turns; escalation to source; atomic admission & share source preservation and atomic admission \\[3pt]
\textbf{SeaMem} & source kept intact; Owners with short descriptions; Family links & structured read with a per-Owner share of the budget; Planner for dependent reads & this paper \\
\bottomrule
\end{tabular}
\end{table*}

Source preservation, hierarchical scopes, relation links and atomic admission each have prior art. What SeaMem adds is the read: scopes fixed before any question and used as units of budget allocation, so that coverage does not depend on what the question resembles, with model planning kept for reads that depend on earlier reads.

\end{document}